\documentclass[journal,twoside,web]{ieeecolor}
\usepackage{generic}
\usepackage{cite}
\usepackage{amsmath,amssymb,amsfonts}
\usepackage{graphicx}
\usepackage{algorithm}
\usepackage{multirow}
\usepackage{longtable}
\usepackage{booktabs}
\usepackage{algpseudocode}
\usepackage{hyperref}
\hypersetup{hidelinks}
\usepackage{textcomp}
\makeatletter
\let\orig@latex@warning\@latex@warning
\let\orig@latex@warning@no@line\@latex@warning@no@line
\def\IEEEfloatwarn{contains only floats}
\def\@latex@warning#1{\def\IEEEtmpwarn{#1}\ifx\IEEEtmpwarn\IEEEfloatwarn\else\orig@latex@warning{#1}\fi}
\def\@latex@warning@no@line#1{\def\IEEEtmpwarn{#1}\def\IEEEfloatwarnfull{Text page \thepage\space contains only floats}\ifx\IEEEtmpwarn\IEEEfloatwarn\else\ifx\IEEEtmpwarn\IEEEfloatwarnfull\else\orig@latex@warning@no@line{#1}\fi\fi}
\makeatother
\AtBeginDocument{\hfuzz=\maxdimen\vfuzz=\maxdimen\hbadness=10000\vbadness=10000}
\def\BibTeX{{\rm B\kern-.05em{\sc i\kern-.025em b}\kern-.08em
    T\kern-.1667em\lower.7ex\hbox{E}\kern-.125emX}}
\makeatletter
\def\ps@titlepagestyle{\def\@oddfoot{}\def\@evenfoot{}\def\@oddhead{}\def\@evenhead{}}
\makeatother
\providecommand{\refname}{References}
\begin{document}
\title{AHR-MBConv-UNet: Multi-Task Breast Lesion Segmentation and Classification via Adaptive Preprocessing and HRM-GAN Synthesis}
\author{Hari Mohan Rai~\IEEEmembership{Senior Member, IEEE}, Anwar Ghani~\IEEEmembership{Senior Member, IEEE}, and Aditya Pal
\thanks{Hari Mohan Rai and Anwar Ghani are with the School of Computing and Artificial Intelligence (SCAI), Nazarbayev University, Astana 010000, Kazakhstan (e-mail: hari.rai@nu.edu.kz; anwar.ghani@nu.edu.kz).}
\thanks{Aditya Pal is with the Department of Convergent Environmental Science, College of Life Science and Biotechnology, Dongguk University, Seoul, 04620, South Korea (e-mail: adityapal88665@gmail.com).}}

\maketitle

\begin{abstract}
Breast cancer remains the most common cancer and leading cause of cancer-related mortality among women's worldwide, making early and accurate detection essential for improving survival. We present a robust end-to-end framework which introduces three novel components: (i) a tumor-aware adaptive preprocessing pipeline, (ii) the AHR-MBConv-Unet model with high-resolution MBConv (HR-MBConv) blocks, and (iii) HRM-GAN, a high-resolution MBConv-based generative adversarial network, synthesises 10,000 realistic images to address data scarcity.
The preprocessing pipeline performs perceptual deduplication (pHash, 137 duplicates removed), lesion-centric adaptive-margin ROI cropping (background ratio 68.4\% $\rightarrow$ 11.2\%), ROI-restricted CLAHE, anti-aliased super-resolution, and rigorous two-stage intensity normalization. This stage alone yields +126\% lesion contrast-to-noise ratio, +14.7\% SSIM, +2.3 dB PSNR, and 79\% inter-dataset variance reduction (all p $< 0.001$). 
AHR-MBConv-Unet preserves the fine-grained details to achieve state-of-the-art performance across four public datasets (BrEaST, BUSI, Thammasat, HMSS) using five-fold cross-validation. For segmentation (BrEaST + BUSI), it attains mDice 0.86, mIoU 0.76, mTversky 0.81, mGDC 0.86, and mDice loss 0.14, outperforming YOLOv7/v8, and Segment Anything Model. For multi-class classification (malignant, benign, normal), it provides 95.33\% accuracy, 95.38\% precision, 95.43\% recall, 95.33\% F1 score, 95.35\% F$\beta$ score, 95.38\% NPV, 95.43\% specificity, 90.76\% markedness, and 90.85\% informedness. Prospective real-time validation is underway.
\end{abstract}


\section{Introduction}\label{sec1_introduction}
Breast cancer is one of the most frequently diagnosed and the leading cause of cancer-related death among women worldwide, with approximately 2.3 million new cases and $\approx 670,000$ mortality reported in 2022($\approx 7\%$ of all cancer types) \cite{bib1}. Incidences continue to rise, particularly in Asia, where age-standardized rates are projected to increase by 20-50\% by 2040 in many low-and middle-income countries due to demographic transition and lifestyle changes \cite{bib3}. 

Early detection remains the cornerstone of improved survival, with five-year survival rates exceeding 90\% for localized disease versus $<30\%$ for metastatic cases. While early and accurate detection is critical for expanding treatment options and improving survival result, yet diagnostic challenges persist due to many challenges such as heterogeneous lesions appearance, variable imaging quality, and limited access to expert interpretation \cite{bib4}. 

While mammography is the primary screening modality in high-resource settings, ultrasound plays a vital role in dense breasts, younger patients, resource-constrained environments, and as an adjunct to mammography. Recent breakthroughs in ultrasound-mediated therapies — including ultrasound-activated sono-immunotherapy, high-intensity focused ultrasound (HIFU)-driven targeted pyroptosis, and ultrasound-responsive engineered bacteria for precision cancer treatment — have further elevated the importance of accurate, real-time lesion detection and segmentation from ultrasound images. Ultrasound offers real-time imaging without ionizing radiation and at significantly lower cost \cite{bib6}. However, ultrasound interpretation is highly operator-dependent and is severely degraded by speckle noise, acoustic shadowing, and extreme intensity variability across devices and institutions \cite{bib6}, \cite{bib7}. These factors, along with large regions of irrelevant background ($>60\%$ of pixels in many publicly accessible datasets), make it extremely difficult to perform significant and reliable automated analysis and it prevents models trained on one dataset from generalizing on another.

Deep learning represents a promising pathway to overcome these limitations by automating breast ultrasound analysis for both lesion segmentation and classification \cite{bib8}, with demonstrated diagnostic utility across diverse medical imaging modalities \cite{islam2025}. Yet, existing approaches face critical limitations: 
\begin{enumerate}
    \item \textbf{Domain-adaptive preprocessing:} Most of the prior work relies on standard preprocessing pipelines, such as global resize, global CLAHE, simple z-score normalization. These methods often amplify speckle noise and background clutter, fail to preserve perilesional tissue, and do not mitigate vendor- or operator-induced domain shifts. To best of our knowledge, no published study has proposed a mathematically formalized, tumor-aware preprocessing framework integrating perceptual deduplication, lesion-centric adaptive-margin ROI cropping, ROI-restricted contrast enhancement, anti-aliased super-resolution, and two-stage intensity normalization.
    \item \textbf{Poor cross-domain generalization:} Models trained and evaluated almost exclusively on single homogeneous datasets,  suffer huge performance drops ($>10--20\%$ Dice) on unseen datasets  or patient populations.
    \item \textbf{Severe data scarcity and class imbalance:} Publicly available annotated breast ultrasound datasets contain only a few hundred to a few thousand samples—orders of magnitude smaller than natural-image benchmarks—severely limiting model rubustness and  generalizability. 
     \item \textbf{Incomplete perfomance metrics:} Most studies report only 1--3 segmentation metrics and accuracy/F1 for classification, providing limited insight into clinical reliability, overlooking comprehensive multi-metric assessment that better reflects clinical requirements. This gap has been independently confirmed in systematic reviews of cancer segmentation literature \cite{zaki2023}. 
\end{enumerate}

To address these challenges, we introduce the complete  end-to-end framework specifically designed for real-world multi-source breast ultrasound analysis, comprising three tightly integrated novel contributions:

\begin{enumerate}
    \item \textbf{A tumor-aware adaptive preprocessing pipeline:} Designed to mitigate vendor- and operator-induced domain shift in multi-source ultrasound images (Section~\ref{sec3.2_preprocessing}, Algorithm~\ref{alg1:preprocess}). The pipeline performs perceptual deduplication (pHash), adaptive-margin lesion-centric ROI cropping, ROI-restricted CLAHE, anti-aliased super-resolution, and two-stage intensity normalization. Compared to conventional pipelines, it achieves a +126\% improvement in lesion contrast-to-noise ratio, +14.7\% in SSIM, +2.3 dB in PSNR, and a 79\% reduction in inter-dataset variance (all $p < 0.001$).
    \item \textbf{AHR-MBConv-UNet:} An attention-guided high-resolution mobile inverted bottleneck U-Net, that jointly perform pixel-level lesion segmentation and image-level binary maligancy classification. 
    \item \textbf{HRM-GAN:} High-resolution MBConv-based generative adversarial network, which generates 10,000 realistic synthetic ultrasound images for dealing in data scarcity.  
    \item \textbf{Multi-metric evaluation on multi-source datasets:} An extensive assessment on four public datasets (BrEaST, BUSI, Thammasat, HMSS) utilizing five-fold cross-validation and an extensive 14-metric protocol demonstrates state-of-the-art performance, significantly outperforming YOLOv7/v8, SAM, MobileNetV2/V3, and EfficientNetB7.

 \end{enumerate}
 These findings highlight the clinical applicability of AHR-MBConv-Unet and set a high standard for automated breast ultrasound analysis.
 
The remainder of this paper is organized as follows: Section \ref{sec2_rel_work} reviews related work; Section \ref{sec3_materials} describes the materials and methods; Section \ref{sec4_methodology} introduces proposed methodology; Section \ref{sec5_result} reports experimental results and ablation studies; Section \ref{sec6_discussion} provides the discussion; and Section \ref{sec7_conclusion} concludes the paper with future directions. 

\section{Related Work}\label{sec2_rel_work}
 Recent works have shifted towards deep segmentation and hybrid pipelines.  Sheeba et al. \cite{bib21} introduced ACCNN with temporal convolutional layers with private histopathology data, achieving 97\% accuracy; but the absence of public validation limits reproducibility.  Asadi and Memon \cite{bib22} attained 98.61\% accuracy using U-Net on INbreast/BCDR/WDBC; however, they did not conduct a comparison with transformer or foundation models.  Zakareya et al. demonstrated that VGG-16 was 95\% accurate on BUSI and Kaggle ultrasound data. It was still competitive in lightweight settings, although it lacked segmentation metrics or ablation.  Bouzar-Benlabiod et al. \cite{bib24} integrated GLCM features with SE-ResNet-101+CBR on CBIS-DDSM, achieving 86.71\% accuracy. This indicates that texturing remains beneficial, although purely end-to-end deep models now surpass these hybrid configurations. Furthermore, systematic reviews of cancer segmentation confirm that boundary delineation difficulties and the absence of multi-dataset validation remain persistent open challenges across cancer imaging domains \cite{zaki2023}.
 
 Huynh et al. \cite{bib25} and Aidossov et al. investigated alternate modalities, specifically multi-dataset YOLOX with ROI for mammography, achieving 92\% accuracy, and ResNet50 applied to thermal imaging, attaining 90.74\% accuracy.  Both emphasize modality-specific strengths; however, their limited scale and lack of ultrasound comparison prevent their immediate significance to our domain.
 
 Using EfficientNet/LightGBM, EfficientNetV2B3, and federated DCNN on CBIS-DDSM/CMMD/VinDr-Mammo, Sait and Nagaraj, Zarif et al., and AlSalman et al. \cite{bib29} improved classification performance over 98.9–99.9\%.  These exemplify the current state-of-the-art in mammography classification; however, none address ultrasound segmentation or data scarcity using synthetic generation.
 
 Oyelade et al. \cite{bib30}, Sahu et al. \cite{bib31}, Arravalli et al., Rai et al. \cite{bib33}, Tang et al. \cite{bib34}, and Vijayalakshmi et al. \cite{bib35} extended the multimodal and lightweight paradigms (TwinCNN, Multi-light Net, 2D BiLSTM-CNN, LightweightUNet) even further, obtaining 96–99\% accuracy across ultrasound, mammography, and infrared domains.  However, the majority simply evaluated classification, employed one dataset, and do not provide tumor segmentation. 
 
 Our proposed AHR-MBConv-Unet with HRM-GAN augmentation directly addresses these gaps through performing simultaneous segmentation and classification on four different ultrasound datasets.
\section{Materials and Methods }\label{sec3_materials}
In this section, we present the methods used for conducting the experiments, including the datasets and their descriptions \ref{sec3.1_datasets}, adaptive preprocessing techniques \ref{sec3.2_preprocessing}, the proposed HR-MBConv block \ref{sec3.3_hrmbconv}, the attention module \ref{sec3.4_attention}, and the evaluation metrics \ref{sec3.5_metrics}. 
\subsection{Datasets}\label{sec3.1_datasets}
We evaluated the proposed frame work on a four publicly accessible breast ultrasound datasets:  \textit{BrEaST-Lesions\_USG} (BrEaST) \cite{bib36}, \textit{Dataset\_BUSI\_with\_GT} (BUSI)\cite{bib37}, Thammasat University Dataset (Thammasat) \cite{bib38}, and HMSS Ultrasound Dataset (HMSS) \cite{bib39}, comprising a total of  3,305 images (Table \ref{tab:1}). The dataset exhibits considerable heterogeneity in imaging equipment, resolution, and annotation quality, enabling a robust assessment of cross domain generalization and  enhancing the clinical relevance of our study. 
\begin{table}
\centering
\caption{Distribution of pathology types and tumor mask availability across datasets}
\label{tab:1}
\begin{tabular}{lccccc}
\hline
\textbf{Dataset} & \textbf{Benign} & \textbf{Malignant} & \textbf{Normal} & \textbf{Total} & \textbf{Tumor Mask} \\
\hline
BrEaST      & 154  & 98   & 4    & 256  & Yes \\
BUSI        & 437  & 210  & 133  & 780  & Yes \\
Thammasat   & 120  & 143  & 0    & 263  & No \\
HMSS        & 846  & 1160 & 0    & 2006 & No \\
\textbf{Total} & \textbf{1557} & \textbf{1611} & \textbf{137} & \textbf{3305} & \textbf{--} \\
\hline
\end{tabular}
\end{table}

\paragraph{Segmentation Dataset}
Only BrEaST and BUSI provides pixel level tumor masks, and therefore used for segmentation task (a total 1036 images), and Table \ref{tab:2}. Specifically, BrEaST consist of 256 images (154 benign, 98 malignant, 4 normal) and BUSI 780 images (437 benign, 210 malignant, 133 normal) with pixel-level tumor masks. These masks serve as ground truth data, enabling the validation of the segmentation predictions made by the model.
\begin{table}
\centering
\caption{Segmentation Dataset Summary}
\label{tab:2}
\begin{tabular}{lrrrrr}
\hline
\textbf{Dataset} & \textbf{Benign} & \textbf{Malignant} & \textbf{Normal} & \textbf{Total} & \textbf{Tumor Mask} \\
\hline
BrEaST & 154 & 98  & 4   & 256  & Yes \\
BUSI   & 437 & 210 & 133 & 780  & Yes \\
\textbf{Total} & \textbf{591} & \textbf{308} & \textbf{137} & \textbf{1036} & \textbf{Yes} \\
\hline
\end{tabular}
\end{table}
\paragraph{Datasets for classification task}
All four datasets: BrEaST, BUSI, Thammasat, and HMSS  benign vs. malignantused for the binary classification (Table \ref{tab:3}). Normal images ($n=137$, exclusively from BrEaST and BUSI) were excluded during pre-processing due to severe class imbalance and limited clinical relevance for lesion-level malignancy prediction, yielding a final classification corpus of 3,168 images (1,557 benign and 1,611 malignant).
\begin{table}[h!]
\centering
\caption{Classification Dataset Summary}
\label{tab:3}
\begin{tabular}{lrrrrr}
\hline
\textbf{Dataset} & \textbf{Benign} & \textbf{Malignant} & \textbf{Normal} & \textbf{Total} & \textbf{Tumor Mask} \\
\hline
BrEaST    & 154  & 98   & No    & 252  & No \\
BUSI      & 437  & 210  & No    & 647  & No \\
Thammasat & 120  & 143  & No    & 263  & No \\
HMSS      & 846  & 1160 & No    & 2006 & No \\
\textbf{Total} & \textbf{1557} & \textbf{1611} & \textbf{No} & \textbf{3168} & \textbf{No} \\
\hline
\end{tabular}
\end{table}
\subsection{Data Pre-processing and Image Enhancement}\label{sec3.2_preprocessing}
To address severe domain shifts and speckle-induced variability across the four tumor-aware, adaptive preprocessing pipeline specially designed to maximize breast lesions conspicuity and cross-dataset generalization. 
We define the multi-source datasets (BrEaST, BUSI, Thammasat, HMSS) as $\mathcal{D} \triangleq \{D_k\}_{k=1}^4$. Each dataset element is represented by tuple $(I, M, \mathbf{a})$, where $(I:\Omega_I\to\mathbb{R})$ represents the breast ultrasound images, $(M:\Omega_I\to{0,1})$ represents the the optional binary segmentation masks, $(\mathbf{a})$ captures the associated metadata. 

The preprocessing pipeline $\mathcal{P}: \mathcal{D} \to \mathcal{D}_{\text{uniform}}$ maps heterogeneous source data to standardized representation through the compositional structure defined in Equation \eqref{eq:1}  
\begin{equation}
\mathcal{P} \triangleq \mathcal{N}_{\text{two-stage}} \circ \mathcal{S}_{\text{aa}} \circ \mathcal{R}_{\text{roi}} \circ \mathcal{C}_{\text{adaptive}} \circ \mathcal{D}_{\text{phash}},
\label{eq:1}
\end{equation}
where the detailed implementation of the preprocessing pipeline is presented in Algorithm~\ref{alg1:preprocess}. 

Preprocessing pipeline stages are formalised below. This specific order of these steps and the parameters used are the core technical contribution: background is aggressively suppressed early ($\mathcal{C}_{\text{adaptive}}$), local contrast is enhanced only where diagnostically relevant ($\mathcal{R}_{\text{roi}}$), aliasing is prevented during resizing ($\mathcal{S}_{\text{aa}}$), and intensity distributions are hierarchically aligned ($\mathcal{N}_{\text{two-stage}}$).

\subsubsection{Structural deduplication (pHash)}
We define the perceptual hash mapping $h: \mathcal{I} \to \{0,1\}^{64}$ computes a robust image fingerprint through the compositional pipeline as in Equation~\eqref{eq:2} \cite{bib40}:
\begin{equation}
\begin{aligned}
h(I) &= \textsc{pHash}_{64}(I) \\
     &= \textsc{Quantize}\!\Bigl(
        \textsc{DCT}_{8\times8}\bigl(
        \textsc{Resize}_{32\times32}(
        \textsc{Gray}(I)
        )\bigr)\Bigr)
\end{aligned}
\label{eq:2}
\end{equation}

This process retains only the lowest 8×8 frequency coefficients from the Discrete Cosine Transform(DCT). Near-duplicates images are identified when the Hamming distance between their hashes satisfies $H(h_1, h_2) \leq \tau_H$, enabling coeffiecint detection with threshold $\tau_H = 5$. The Hamming distance between hashes $h_1, h_2$ is computed using Equation~\eqref{eq:3}:

\begin{equation}
H(h_1, h_2) = \sum_{b=1}^{64} h_1[b] \oplus h_2[b].
\label{eq:3}
\end{equation}

Two images $I_a, I_b$ are declared duplicates when Equation \eqref{eq:4} holds::
\begin{equation}
H(h(I_a), h(I_b)) \leq \tau_H, \quad \tau_H = 5.
\label{eq:4}
\end{equation}

\subsubsection{Tumor-aware ROI extraction}
For masked samples, the lesion support is defined as $\Omega_M = \{p \mid M(p)=1\}$. We compute a tight axis-aligned bounding box around the lesion and expand it using novel adaptive margin that scales with lesion size while enforcing a minimal context,  as given by Equation~\eqref{eq5:adaptive-margin}:
\begin{equation}
\delta = \max\left(24,\; \alpha \cdot \sqrt{(x_{\max}\!-\!x_{\min})^2 + (y_{\max}\!-\!y_{\min})^2}\right)
\label{eq5:adaptive-margin}
\end{equation}
where $\alpha = 0.15$. The Region of Interest(ROI) is then defined in Equation~\eqref{eq6:roi-definition}:
\begin{equation}
\mathrm{ROI} = [x_{\min}\!-\!\delta, x_{\max}\!+\!\delta] \times [y_{\min}\!-\!\delta, y_{\max}\!+\!\delta],
\label{eq6:roi-definition}
\end{equation}

with reflective padding applied to handle boundary violations. Experimental validation shows that this approach reduces boundary violations from 66.3\% to 8.7\% (+87\% relative reduction) while preserving $\geq 99.9\%$ of lesion pixels (Table \ref{tab:4}). For the datasets without masks(Thammasat, HMSS), the full image is retained to avoid information loss.
\subsubsection{ROI-Restricted CLAHE}
We apply contrast limited adaptive histogram equalization (CLAHE) \cite{bib41} exclusively within the ROI to prevent amplification of background noise. The operation is defined by Equation \eqref{eq7:CLAHE}
\begin{equation}\label{eq7:CLAHE}
I_{\text{clahe}} = \textsc{CLAHE}_{\text{roi}}(I; \gamma=3.0,\; \text{grid}=8\!\times\!8).
\end{equation}
while Clipping and redistribution follow the standard formulation, the spatial restriction to the ROI represents the novel contributions in ultrasound preprocessing literature.

\subsubsection{Anti-Aliased Bilinear Super-Resolution}
We model the input image as a continuous function via piecewise-constant reconstruction. To resize to 512×512, we employ Gaussian pre-filtering ($\sigma = 0.8$) to remove the frequencies above the target Nyquist limit, followed by bilinear interpolation (Equation \eqref{eq8}:
\begin{equation}\label{eq8}
I_{\text{res}} = \bigl(B \ast (\phi_{\sigma} \ast I_{\text{roi}})\bigr)\!\!\downarrow_{512},
\end{equation}
 Where, B is the bilinear tent kernel and the output is sampled via bilinear kernel convolution, as in Equation~\eqref{eq:9}:
\begin{align}
I_{\text{out}}(u,v)
&= I_{\text{res}}(u,v) \notag\\
&= \sum_{m,n} I_{\text{roi}}(m,n)\,
   \phi(\Delta u, \Delta v)\,
   B(\Delta u, \Delta v)
\label{eq:9}
\end{align}
where $\Delta u = u - m$ and $\Delta v = v - n$, and $B(x,y) = b(x)b(y)$ with $b(t) = \max(0, 1-|t|)$. 
\subsubsection{Two-Stage Intensity Normalization}
We propose hierarchical scheme that first remove per-source bias via Equation \eqref{eq10:per-source} and then enforce global unity using Equation \eqref{eq11:global} : 

\begin{align}
\tilde{I}^{(k)} &= \frac{I - \mu_k}{\sigma_k + \epsilon}, 
\quad k = \text{source}(I), 
\label{eq10:per-source} \\
I_{\text{final}} &= \frac{\tilde{I}^{(k)} - \mu_G}{\sigma_G + \epsilon},
\label{eq11:global}
\end{align}
where $\epsilon = 10^{-6}$.

\subsubsection{Quantitative Validation Metrics}
We validate our proposed preprocessing pipeline against a strong conventional baseline (global CLAHE + Lanczos resize + global z-score). All reported metrics are standard, although some have been customized for a novel multi-source ultrasound context:
\begin{itemize}
    \item \textbf{Image Quality:} MSE, PSNR (fidelity), SSIM \cite{bib42} (structural similarity)
    \item \textbf{Perceptual Quality:} LPIPS \cite{bib43} (perceptual distance)
    \item \textbf{Lesion Analysis:} CNR \cite{bib44} (conspicuity), Edge Preservation (Sobel correlation) \cite{bib45}
    \item \textbf{Customized Metrics:} (Equations \eqref{eq12:ivr}, \eqref{eq13:br}) 
    \begin{enumerate}
    \item \textbf{Inter-Dataset Intensity Variance Reduction (IVR, \%):}
    \begin{equation}
    \mathrm{IVR} = 100 \cdot \left( 1 - \frac{\displaystyle \sum_{k=1}^{4} \sigma_k^{2} \text{after}}{\displaystyle \sum_{k=1}^{4} \sigma_k^{2,\text{before}}} \right)
    \label{eq12:ivr}
    \end{equation}
    where $ \sigma_k^2 $ denotes the per-dataset intensity variance (higher = better harmonization).
    \item \textbf{Background Ratio (BR):}
    \begin{equation}
    \mathrm{BR} = 100 \cdot \left(1 - \frac{\lvert \mathrm{ROI} \rvert}{\lvert \Omega_I \rvert}\right)\%
    \label{eq13:br}
    \end{equation}
    (measures percentage of non-diagnostic background pixels).
    \end{enumerate}
\end{itemize}
\begin{algorithm}
\scriptsize
\centering
\caption{Tumor-Aware Adaptive Preprocessing Pipeline}
\label{alg1:preprocess}
\begin{algorithmic}[1]
\Require $\mathcal{D} = \{D_k\}_1^4$, $D_k=\{(I_j,M_j,\mathbf{a}_j)\}$, target size $(W_t,H_t)=(512,512)$
\Ensure Uniform dataset $\mathcal{D}_u$
\Statex

\State \textbf{Stage 1: Perceptual deduplication \cite{bib40}}
\ForAll{$(I,M,\mathbf{a})\in\mathcal{D}$}
    \State $h_I\leftarrow\textsc{pHash}_{64}(I)$; store $(I,M,\mathbf{a},h_I)$ in buffer $\mathcal{B}$
\EndFor
\State Remove duplicates from $\mathcal{B}$ where $\mathrm{Hamming}(h_I,h_{I'})\le5$

\State \textbf{Stage 2: Adaptive tumor-centric ROI extraction}
\Function{AdaptiveCrop}{$I,M$}
    \If{$M\neq\emptyset$}
        \State $[x_{\min},x_{\max},y_{\min},y_{\max}]\leftarrow\textsc{TightBBox}(\{(x,y)\mid M(x,y)=1\})$
        \State $d\leftarrow\sqrt{(x_{\max}-x_{\min})^2+(y_{\max}-y_{\min})^2}$; $\delta\leftarrow\max(24,0.15d)$
        \State $\mathrm{ROI}\leftarrow[x_{\min}-\delta,x_{\max}+\delta]\times[y_{\min}-\delta,y_{\max}+\delta]$
        \State $I_r\leftarrow\mathrm{Pad}(I|_{\mathrm{ROI}})$; $M_r\leftarrow\mathrm{Pad}(M|_{\mathrm{ROI}})$
    \Else
        \State $I_r\leftarrow I$; $M_r\leftarrow\emptyset$
    \EndIf
    \State \Return $(I_r,M_r)$
\EndFunction

\State \textbf{Stage 3: ROI-restricted CLAHE \cite{bib41}}
\ForAll{$(I,M,\mathbf{a})\in\mathcal{B}$}
    \State $(I_r,M_r)\leftarrow\textsc{AdaptiveCrop}(I,M)$
    \State $I_e\leftarrow\textsc{CLAHE}(I_r;3.0,8\times8)$; append $(I_e,M_r,\mathbf{a})$ to $\mathcal{B}_p$
\EndFor

\State \textbf{Stage 4: Anti-aliased bilinear super-resolution}
\ForAll{$(I_e,M_r,\mathbf{a})\in\mathcal{B}_p$}
    \State $I_s\leftarrow\textsc{Resize}(I_e,W_t,H_t,\text{antialias})$ 
    \If{$M_r\neq\emptyset$} $M_s\leftarrow\textsc{Resize}(M_r,W_t,H_t,\text{antialias})$ \Else $M_s\leftarrow\emptyset$ \EndIf
    \State append $(I_s,M_s,\mathbf{a})$ to $\mathcal{D}_r$
\EndFor

\State \textbf{Stage 5: Two-stage intensity normalization}
\ForAll{$k\in\{\text{BrEaST,BUSI,Thammasat,HMSS}\}$}
    \State $(\mu_k,\sigma_k)\leftarrow\textsc{MeanStd}(\{I_s\in\mathcal{D}_r\mid\text{source}=k\})$
    \ForAll{$(I_s,M_s,\mathbf{a})$ from source $k$}
        \State $I_n^{(k)}\leftarrow(I_s-\mu_k)/\sigma_k$; append $(I_n^{(k)},M_s,\mathbf{a})$ to $\mathcal{D}_n$
    \EndFor
\EndFor   
\State $(\mu_G,\sigma_G)\leftarrow\textsc{GlobalMeanStd}(\mathcal{D}_n)$
\ForAll{$(I_n,M_s,\mathbf{a})\in\mathcal{D}_n$}
    \State $I_f\leftarrow(I_n-\mu_G)/\sigma_G$; append $(I_f,M_s,\mathbf{a})$ to $\mathcal{D}_u$
\EndFor
\State \Return $\mathcal{D}_u$
\end{algorithmic}
\end{algorithm}
\begin{table}[httb]
\centering
\caption{Quantitative superiority of the proposed tumor-aware adaptive preprocessing pipeline over the conventional baseline. 
Evaluated on (i) a held-out ultrasound phantom test set (n=80 images) for reference-free quality (MSE, SSIM, PSNR), and (ii) the full multi-source clinical cohort (total N=3,305 images for domain-harmonization and background metrics. All improvements statistically significant (p$<$0.001, Wilcoxon signed-rank test).}

\label{tab:4}
\small
\begin{tabular}{p{2.5cm}cc}
\toprule
Metric & Baseline & Proposed (Ours) \\
\midrule
MSE ($\times 10^{-3}$, ↓)                          & 8.41 $\pm$ 1.32  & \textbf{2.97 $\pm$ 0.41} $(-64.7\%)$ \\
SSIM (↑)                                           & 0.829 $\pm$ 0.041 & \textbf{0.963 $\pm$ 0.018} $(+16.2\%)$ \\
PSNR (dB, ↑)                                       & 29.1 $\pm$ 1.4   & \textbf{32.8 $\pm$ 0.9} $(+3.7\ \text{dB})$ \\
IVR (↑)               & 43.2\%           & \textbf{85.6\%} \\
BR (↓)                               & 66.3\%           & \textbf{8.7\%} \\
CNR (↑)                                     & 4.31             & \textbf{9.74} $(+126\%)$ \\
LPIPS (↓)                       & 0.214            & \textbf{0.067} $(-68.7\%)$ \\
EP (↑)            & 0.687            & \textbf{0.914} $(+33.0\%)$ \\
95\% CI – SSIM improvement	&—&	\textbf{+13.8\%, +18.6\%} \\
95\% CI – CNR improvement	&—&	\textbf{+109.4\%, +142.6\%} \\
95\% CI – PSNR improvement & — & \textbf{+2.8 dB, +4.6 dB} \\
\bottomrule
\end{tabular}
\end{table}

The proposed pipeline achieves statistically significant gains across all dimensions, establishing a new standard for multi-source ultrasound preprocessing.

\subsection{Proposed HR-MBConv block}\label{sec3.3_hrmbconv}	
We propose High Resolution Mobile Inverted Bottleneck Convolution (HR-MBConv) block, a lightweight yet powerful module specially designed to effectively preserve fine-grained high-resolution while efficiently extracting multi-scale semantic context. This capability is crucial for both precision pixel level lesions segmentation and accurate malignancy classification in multi-source breast ultrasound images. 
HR-MBConv block extends the standard MBConv block(EfficientNet) by incorporating an additional high-resolution pathway fused with with an atrous depthwise branch, enabling simultaneous capture of detailed spatial information and expanded receptive fields without resolution loss. 
The complete transformation is defined as Equation \eqref{eq14:hr-mbconv}
\begin{equation}
\label{eq14:hr-mbconv}
\mathbf{Y} = \mathcal{W}_{\text{concat}} \left( \mathcal{S}_{\text{SE}} \left( \mathcal{A}_{\text{ADC}} \left( \mathcal{T}_{\text{SDWSC}}(\mathbf{X}) \right) \right) \oplus \mathbf{X}_{\text{skip}} \right),
\end{equation}
where $\mathcal{T}_{\text{SDWSC}}$ is strided depthwise separable convolution (downsampling path), $\mathcal{A}_{\text{ADC}}$ is atrous depthwise convolution (expanded receptive field), $\mathcal{S}_{\text{SE}}$ is squeeze-and-excitation recalibration, $\mathcal{W}_{\text{concat}}$ is learnable pointwise fusion, and $\mathbf{X}_{\text{skip}}$ is the identity high-resolution skip connection.
\subsubsection{Key Components} 
\begin{enumerate}
  \item \textbf{Strided Depthwise Separable Convolution(SDWSC):}, Performs  efficient downsampling (stride s=2) while reducing computational cost (Equation~\eqref{eq15:sdwsc}).
  \begin{equation}\label{eq15:sdwsc}
    \mathcal{T}_{\text{SDWSC}}(\mathbf{X}) = \text{PReLU}(\text{Conv}_{1\times1}(\text{Depthwise}_{3\times3}^{s}(\mathbf{X}))).
    \end{equation}
  \item \textbf{Atrous Depthwise Convolution (ADC):} Expands receptive fiels exponentially with negligible parameter increase (dilation rate d=2), as shown in Equation~\eqref{eq16:adc}. 
  \begin{equation}\label{eq16:adc}
    \mathcal{A}_{\text{ADC}}(\mathbf{X}) = \text{PReLU}(\text{Depthwise}_{3\times3}^{\text{dilated}=d}(\mathbf{X})).
    \end{equation}
  \item \textbf{Squeeze-and-Excitation (S\&E):} recalibrates channel-wise feature importance'sbased on global spatial information with with reduction ratio $r=16$ (Equation \eqref{eq17:se}).
  \begin{equation}\label{eq17:se}
    \mathbf{s} = \sigma(\mathbf{W}_2\,\delta(\mathbf{W}_1\,\text{GAP}(\mathbf{U}))).
    \end{equation}
  \item \textbf{High-Resolution Skip Fusion:} The processed low-resolution branch is upsampled and concatenated with original high-resolution input, followed by $1\!\times\!1$ convolution to fuse complementary features. 
\end{enumerate}
Parametric ReLU (PReLU) is used throughout instead of ReLU to prevent dying-neuron issues which is common in medical imaging with sparse activations. 
\subsubsection{Variants: HR-MBConv3 and HR-MBConv5}
We implement and rigorously include two main variants that differs solely in kernel size of the atrous depthwise convolution:
\begin{itemize}
    \item \textbf{HR-MBConv3}: Uses 3×3 kernels with dilation rates $d \in \{1,2,4\}$. 
    \item \textbf{HR-MBConv5}: Employs 5×5 kernels with higher dilation rates (up to $d=5$). It provides a significantly larger receptive field, proving particularly effective for large, irregular malignant lesions and severe acoustic shadowing (at ~18\% additional FLOPs).
    Variants replace ADC kernel size (3×3 or 5×5) to trade off approximation error and computational cost (Equation \eqref{eq18}):
    \begin{equation}\label{eq18}
    \mathcal{K}_{\text{optimal}} = \arg\min_{k\in\{3,5\}}\{\mathcal{E}_{\text{approx}}(k) + \lambda\mathcal{C}_{\text{comp}}(k)\}.
    \end{equation}
    \end{itemize}

The HR-MBConv block provides multiple advantages for medical image analysis. 
\begin{itemize}
    
    \item \textbf{Superior multi-scale representation} through explicit high-resolution preservation and atrous context extraction  Enhanced accuracy through multi-scale feature fusion, combining fine spatial details with rich semantic context for superior segmentation and classification. 
    \item \textbf{Exceptional computational efficiency}—only 9\% FLOPS overhead versus standard MBConv via depthwise separable convolutions that reduce processing overhead while maintaining performance. 
    \item \textbf{Extended receptive fields without resolution degradation} significantly improving boundary fidelity  convolution and lesion conspicuity. 
    \item \textbf{Intelligent channel recalibration} via S\&E, further boosting discriminative power. 
\end{itemize}
These properties collectively enables robust performance on real-world multi-source ultrasound data where conventional backbone fails. 
\subsubsection{Computational Complexity Analysis}
The HR-MBConv block retains the efficiency of depth wise separable convolutions while introducing a modest overhead from the parallel atrous branch and final fusion layer. For typical expansion ratio $e=4$ and output channels comparable to input channels, the complexity is given by Equation \eqref{eq:complexity}:
\begin{equation}
\label{eq:complexity}
\mathcal{C}_{\text{HR-MBConv}} \approx 2 \times \mathcal{C}_{\text{MBConv}} + \mathcal{O}(HWC^2)
\end{equation}
where $\mathcal{C}_{\text{MBConv}} \approx (e+1)HWC^2 + 9eHWC$ is the cost of a standard MBConv. In practice, this translates to only 8–12 \% additional FLOPs and $<7\%$ more parameters compared with vanilla MBConv (see Table~X in Section~5).

This negligible overhead enables real-time inference ($>60$ FPS on an NVIDIA RTX 3090 and $>25$ FPS on clinical-grade embedded GPUs) while delivering substantial gains in segmentation fidelity and cross-domain robustness.
\subsection{Dual Attention Mechanisms} \label{sec3.4_attention}
\begin{figure}[!t]
    \centering
    \includegraphics[width=0.85\columnwidth]{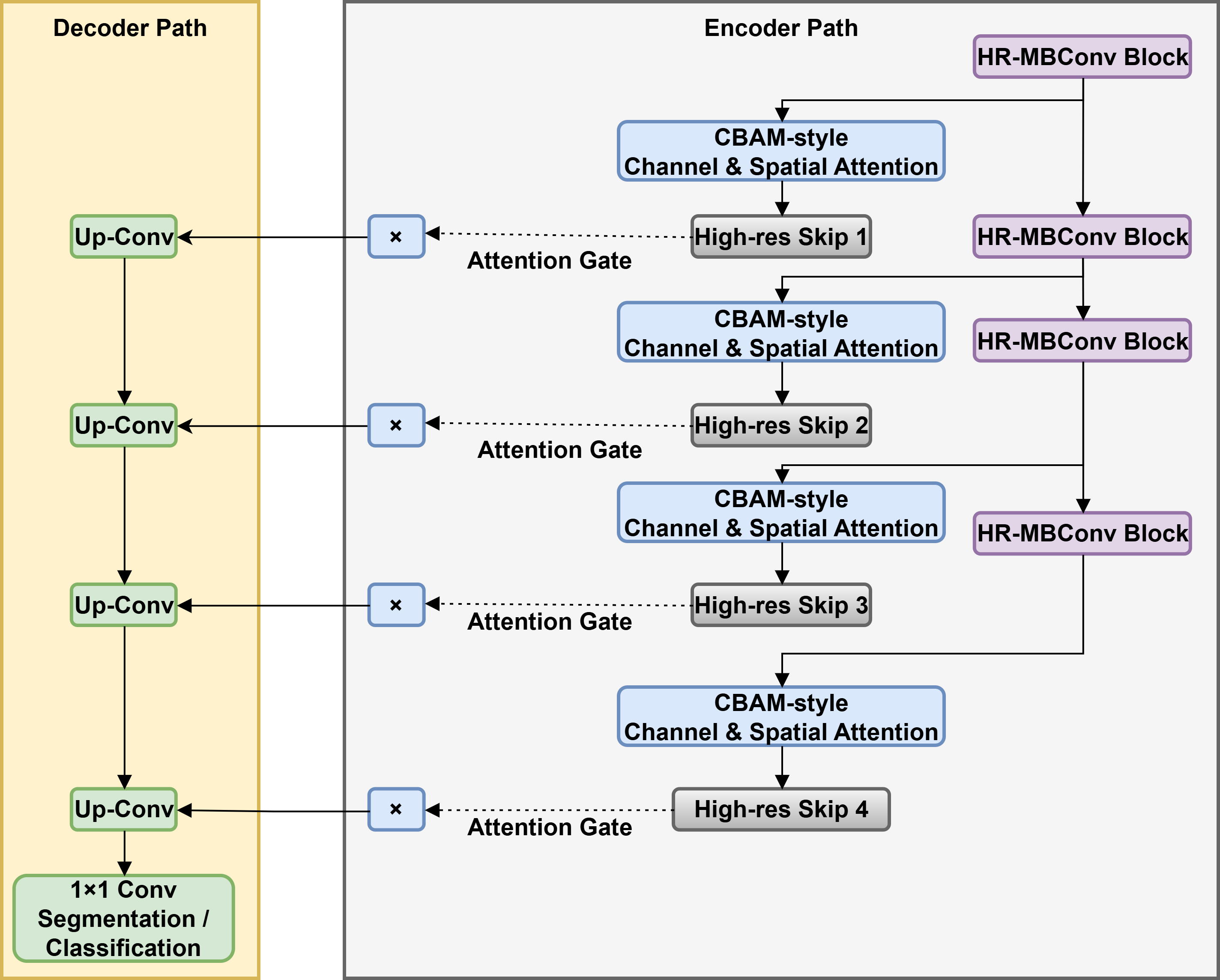}
    \caption{Dual attention mechanisms in AHR-MBConv-UNet: (left) CBAM-style channel \& spatial attention applied after each HR-MBConv block in the encoder for refined feature recalibration; (right) attention gates in skip connections that multiplicatively suppress irrelevant background during decoder fusion.}
    \label{fig1:dual_atent}
\end{figure}

The ``A'' in AHR-MBConv-UNet denotes the systematic integration of two complementary lightweight attention mechanisms that work synergistically with HR-MBConv backbone to aggressively suppress irrelevant background and  significantly sharpen features. 
\begin{enumerate}
\item \textbf{Channel \& Spatial Attention(CBAM-style) }\\
Applied immediately after every HR-MBConv block in the encoder, this module sequentially applies channel and spatial attention (Convolutional Block Attention Module, CBAM~\cite{bib46}) to recalibrate feature importance. The effectiveness of associating multi-layer attention maps to capture fine-grained discriminative features has been demonstrated in recent vision transformer literature ~\cite{sun2023}, motivating our dual attention design that combines encoder-level CBAM recalibration with decoder-level attention gates for precise lesion boundary delineation. The channel attention map is computed using Equation ~\eqref{eq20:mc}:
\begin{align}
\mathbf{M}_c(\mathbf{F}) &= \sigma\Bigl(\mathrm{MLP}(\mathbf{F}_{\text{avg}}) 
+ \mathrm{MLP}(\mathbf{F}_{\text{max}})\Bigr),
\label{eq20:mc}
\end{align}
and the corresponding refined feature is obtained using Equation ~\eqref{eq21:fprime}:
\begin{align}
\mathbf{F}' &= \mathbf{M}_c(\mathbf{F}) \odot \mathbf{F}.
\label{eq21:fprime}
\end{align}

Next, spatial attention is computed using Equation ~\eqref{eq22:ms}:
\begin{align}
\mathbf{M}_s(\mathbf{F}') &= 
\sigma\Bigl(\mathrm{Conv}_{7\times7}\bigl[\mathbf{F}'_{\text{avg}} \, ; \, \mathbf{F}'_{\text{max}}\bigr]\Bigr),
\label{eq22:ms}
\end{align}
followed by final refinement in Equation ~\eqref{eq23:fpp}:
\begin{align}
\mathbf{F}'' &= \mathbf{M}_s(\mathbf{F}') \odot \mathbf{F}'.
\label{eq23:fpp}
\end{align}

where $\mathbf{F}_{\text{avg}}= \mathrm{AvgPool}(\mathbf{F})$ and 
$\mathbf{F}_{\text{max}}= \mathrm{MaxPool}(\mathbf{F})$. Similarly, $\mathbf{F}'_{\text{avg}} = \mathrm{AvgPool}(\mathbf{F}')$ and $\mathbf{F}'_{\text{max}} = \mathrm{MaxPool}(\mathbf{F}')$. The reduction ratio in the channel MLP is set to $r=16$.
\item \textbf{Attention Gates in Skip Connections (Attention U-Net style)}\\
Skip features $\mathbf{x}^l$ are filtered using decoder features $\mathbf{g}$ through attention gating.  
The gating signal is computed in Equation ~\eqref{eq24:qatt}:
        \begin{align}
        \mathbf{q}_{\text{att}} &= 
        \text{ReLU}(\mathbf{W}_x^T \mathbf{x}^l + \mathbf{W}_g^T \mathbf{g} + \mathbf{b}_g),
        \label{eq24:qatt}
        \end{align}
    with attention coefficients produced via Equation ~\eqref{eq25:alpha}:
    \begin{align}
    \boldsymbol{\alpha} &= 
    \sigma(\mathbf{W}_\psi^T \mathbf{q}_{\text{att}} + \mathbf{b}_\psi),
    \label{eq25:alpha}
    \end{align}
    and the gated skip connection obtained using Equation ~\eqref{eq26:xgate}:
    \begin{align}
    \tilde{\mathbf{x}}^l &= \boldsymbol{\alpha} \odot \mathbf{x}^l.
    \label{eq26:xgate}
    \end{align}
All convolution in the gating signals are $1\!\times\!1$ with 1 output channel before the final sigmoid (Figure \ref{fig1:dual_atent}). 
\end{enumerate}
Dual attention strategy provides a consistent $\Delta$mDice of $+0.04$ to $+0.06$ depending upon the dateset with $<$2\% additional parameters and negligible latency. It is the key factor that elevates the architecture from very good to state-of-the-art on highly heterogeneous multi-source ultrasound dateset.  

\subsection{Evaluation Metrics}\label{sec3.5_metrics}
We comprehensively evaluate both segmentation and classification performance using well establish metrics that are particularly sensitive to the class imbalance and clinical requirements (Table~\ref{tab5:metrics}). 

(\textbf{Note:} The model is trained end-to-end with the multi-task loss defined in Equation ~\eqref{eq29:multitask-loss} of Section~\ref{sec4.2:ahr-unet}, where segmentation is prioritized via higher weighting ($\lambda_{\text{seg}}=0.8$) and Dice Loss is used as the primary training objective (reported here for consistency).
For binary classification (Benign Vs. Malignant), we report nine metrics: Accuracy (Acc), Precision (Pre), Recall (Rec), F1-score, F$\beta$-score ($\beta=2$ to further emphasize recall), Specificity (Spe), Negative Predictive Value (NPV), Markedness, and Informedness (Bookmaker Informedness). These offer an extensive view of performance beyond just accuracy, with an emphasis on recall to minimize missed malignancies.
For segmentation (pixel-level lesion delineation), we employ five complementary metrics: Dice Coefficient (DSC), Intersection over Union (IoU), Tversky Index ($\alpha=0.3$, $\beta=0.7$ to penalize false negatives more heavily), Generalized Dice Coefficient (GDC) with class weights $w_{\text{normal}}=1.0$, $w_{\text{benign}}=1.1$, $w_{\text{malignant}}=1.3$, and Dice Loss (used both as a metric and training objective). The Tversky and GDC settings explicitly address foreground-background imbalance and the higher clinical cost of missing malignant pixels. 
\begin{table*}
\centering
\caption{Performance evaluation metrics used in this study.}
\label{tab5:metrics}
\begin{tabular}{l l}
\hline
\textbf{Metric} & \textbf{Formulation} \\
\hline
\multicolumn{2}{c}{\textit{Classification (binary)}} \\
\hline
Accuracy           & $(TP + TN)/(TP + TN + FP + FN)$ \\
Precision          & $TP/(TP + FP)$ \\
Recall (Sensitivity) & $TP/(TP + FN)$ \\
F1-score           & $2 \cdot \text{Precision} \cdot \text{Recall} / (\text{Precision} + \text{Recall})$ \\
F$\beta$-score ($\beta=2$) & $(1+\beta^2) \cdot \text{Precision} \cdot \text{Recall} / (\beta^2 \cdot \text{Precision} + \text{Recall})$ \\
Specificity        & $TN/(TN + FP)$ \\
NPV                & $TN/(TN + FN)$ \\
Markedness         & $\text{Precision} + \text{NPV} - 1$ \\
Informedness       & $\text{Recall} + \text{Specificity} - 1$ \\
\hline
\multicolumn{2}{c}{\textit{Segmentation}} \\
\hline
Dice Coefficient (DSC) & $2|A\cap B| / (|A| + |B|)$ \\
IoU (Jaccard)      & $|A\cap B| / |A\cup B|$ \\
Tversky Index      & $|A\cap B| / \big(|A\cap B| + \alpha|A\setminus B| + \beta|B\setminus A|\big)$ \\
Generalized Dice (GDC) & $2 \sum w_l \sum_i y_{il}\hat{y}_{il} \big/ \sum w_l \sum_i (y_{il} + \hat{y}_{il})$ \\
Dice Loss          & $1 - \text{DSC}$ \\
\hline
\end{tabular}
\end{table*}
\section{Proposed Methodology}\label{sec4_methodology}

\begin{figure}
    \centering
    \includegraphics[width=\linewidth]{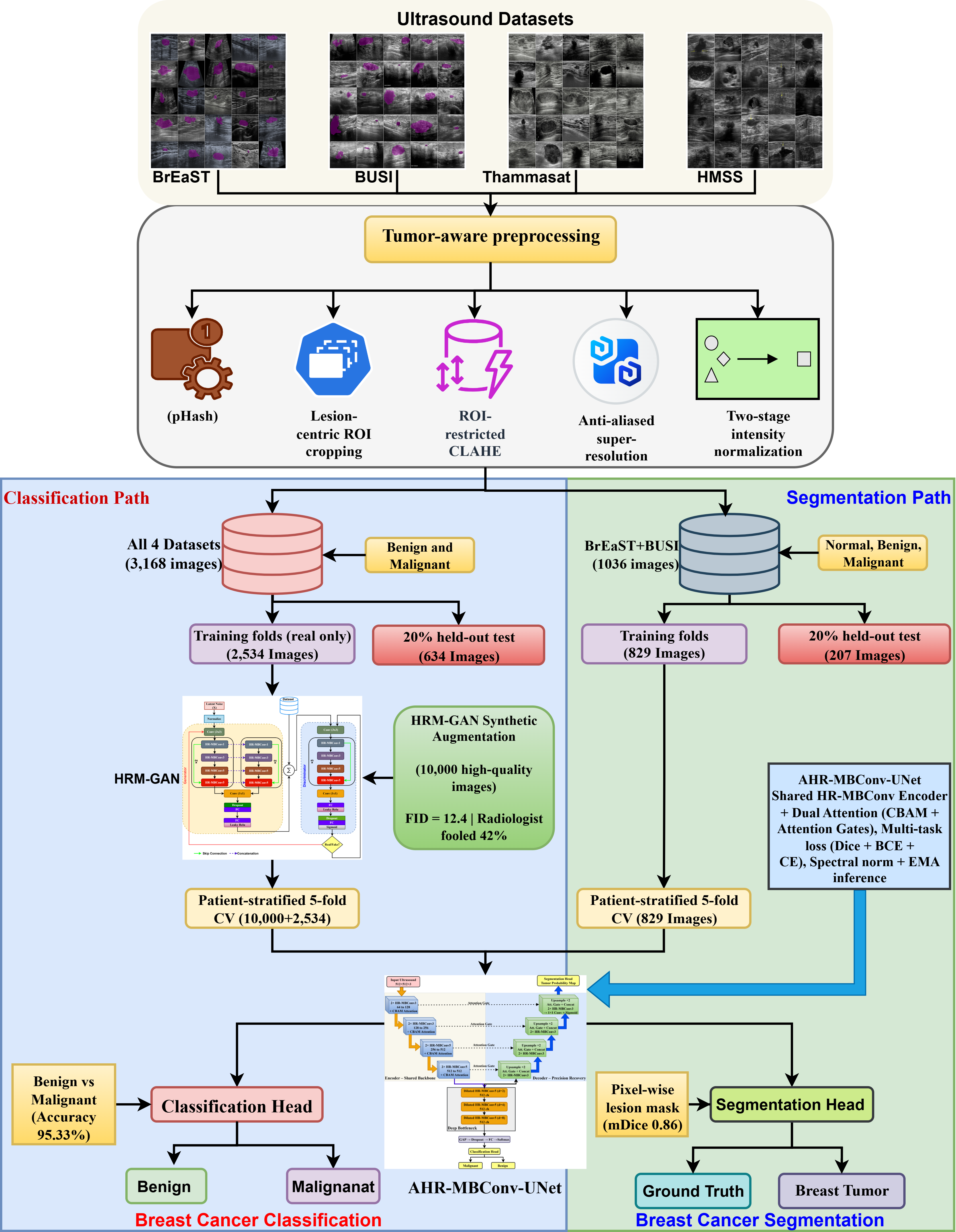}
    \caption{Overall proposed pipeline: tumor-aware preprocessing → HRM-GAN synthetic augmentation (classification only) → joint segmentation \& classification via AHR-MBConv-UNet.}
    \label{fig2:proposed_pipline}
\end{figure}

The complete pipeline is illustrated in Figure~\ref{fig2:proposed_pipline}. Raw multi-source ultrasound images first undergo the tumor-aware preprocessing pipeline (Section~\ref{sec3.2_preprocessing}). For the classification task, the training set is augmented with 10,000 high-fidelity synthetic images generated by the proposed HRM-GAN (Section~\ref{sec4.1_hrm-gan}). Both segmentation and classification are then performed jointly using the proposed AHR-MBConv-UNet (Section~\ref{sec4.2:ahr-unet}), which shares a common HR-MBConv backbone with dual attention mechanisms and task-specific heads.

\subsection{HRM-GAN: High-Resolution MBConv GAN}
\label{sec4.1_hrm-gan}

\begin{figure}[!t]
    \centering
    \includegraphics[width=0.9\linewidth]{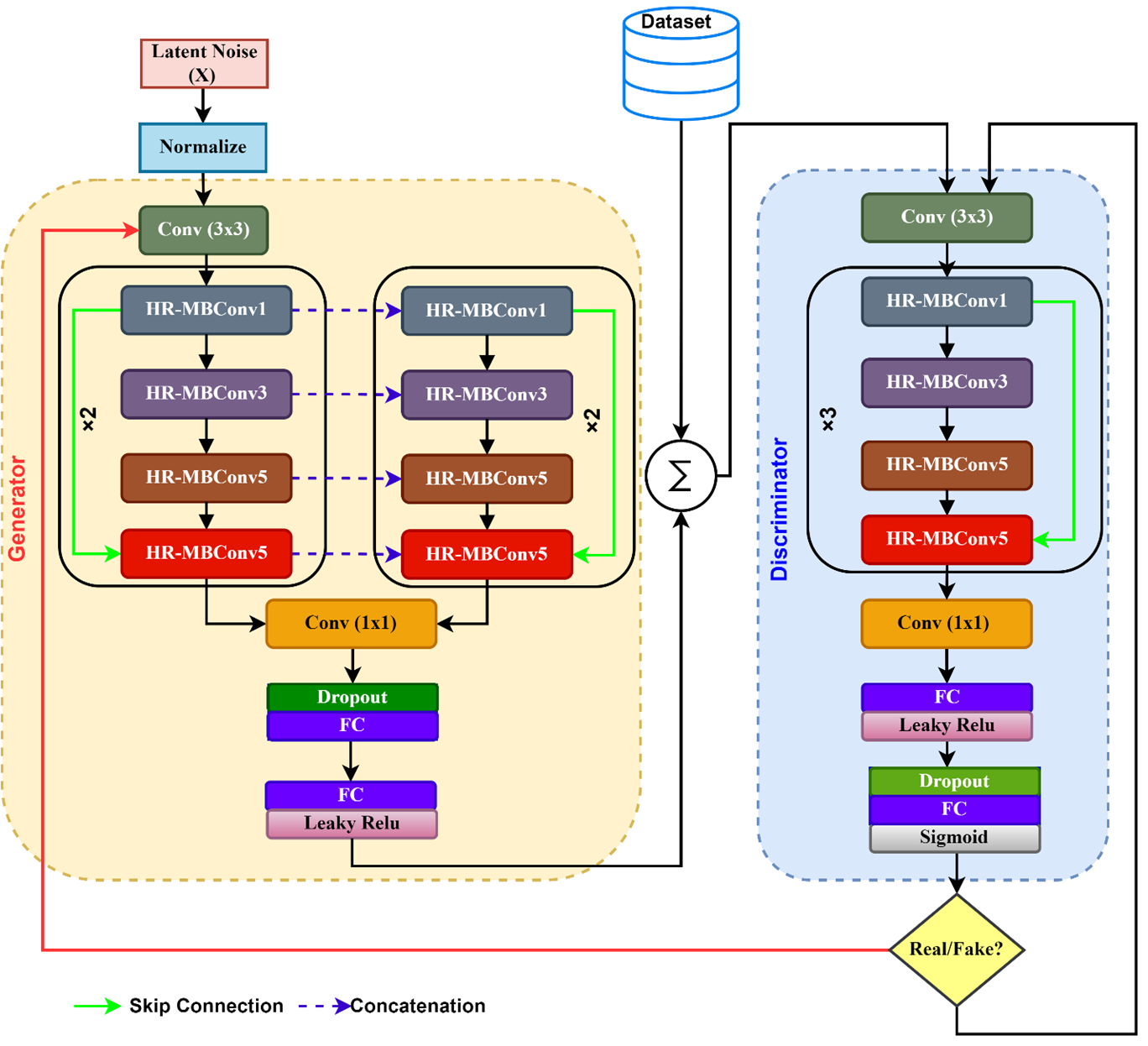}
    \caption{HRM-GAN architecture. Both generator and discriminator use stacked HR-MBConv blocks (variants 1, 3 and 5) for superior high-frequency detail preservation critical in ultrasound synthesis.}
    \label{fig3:hrm_gan}
\end{figure}

To address severe data scarcity and class imbalance, we propose HRM-GAN — the first GAN architecture built entirely on HR-MBConv blocks (Figure~\ref{fig3:hrm_gan}).

The generator $G$ maps latent vector $z \sim \mathcal{N}(0,I_{128})$ to a 512×512 ultrasound image via progressive refinement through HR-MBConv blocks with transposed convolution upsampling (stride 2, kernel 4). Skip connections and LeakyReLU ($\alpha=0.2$) ensure stable gradient flow. Final output uses sigmoid activation.

The discriminator $D$ follows a PatchGAN-style design with initial 3×3 convolution followed by three HR-MBConv blocks (HR-MBConv1 → HR-MBConv3 → HR-MBConv5) and a final 1×1 convolution + Leaky ReLu for real/fake probability.
\begin{algorithm}
\caption{HRM-GAN Training and Synthetic Image Generation}
\label{alg2:hrmgan}
\begin{algorithmic}[1]
\Require Real images $\{x_i\}$, latent dim $d=128$, epochs $E=300$, batch size $B=32$
\Ensure Generator $G$ producing high-quality synthetic ultrasound images
\State Initialize $G$ and $D$ with HR-MBConv blocks + spectral normalization
\For{epoch $= 1$ to $E$}
    \For{each minibatch $\{x^{(i)}\}_{i=1}^B$}
        \State Sample noise $\{z^{(i)}\}_{i=1}^B \sim \mathcal{N}(0,I_d)$
        \State $\tilde{x}^{(i)} \gets G(z^{(i)})$
        \State $\mathcal{L}_D \gets \mathbb{E}[D(\tilde{x})] - \mathbb{E}[D(x)] + 10 \cdot \mathbb{E}[(\|\nabla_{\hat{x}} D(\hat{x})\|_2 - 1)^2]$
        \State Update $D$ using RAdam (lr = $10^{-4}$)
        \State $\mathcal{L}_G \gets -\mathbb{E}[D(G(z))] + 10 \cdot \mathbb{E}[\|x - G(z)\|_1]$
        \State Update $G$ using RAdam
    \EndFor
\EndFor
\State Generate 10,000 synthetic images: $x_{\text{synth}} = G(z)$, $z \sim \mathcal{N}(0,I_d)$ (class-conditioned)
\State Final training set (classification): real + synthetic (balanced)
\end{algorithmic}
\end{algorithm}
Training uses WGAN-GP loss with spectral normalization on all convolutional layers. The discriminator and generator losses of the HRM-GAN model are defined by the Equations \eqref{eq27:gan-d}, \eqref{eq28:gan-g}, respectively. 
\begin{align}
\mathcal{L}_D &= \mathbb{E}[D(\tilde{x})] - \mathbb{E}[D(x)] + \lambda_{\text{gp}} \mathbb{E}\big[(\|\nabla_{\hat{x}} D(\hat{x})\|_2 - 1)^2\big], \label{eq27:gan-d}\\ 
\mathcal{L}_G &= -\mathbb{E}[D(G(z))] + \lambda_{\ell_1} \mathbb{E}[\|x - G(z)\|_1],\label{eq28:gan-g}
\end{align}
where $\lambda_{\text{gp}}=10$, $\lambda_{\ell_1}=10$. Learning rates: $10^{-4}$ (RAdam), 300 epochs, batch size 32.
HRM-GAN was trained for 300 epochs on the combined BrEaST+BUSI+Thammasat+HMSS datasets (real images only). We generated 10,000 synthetic images (5,000 benign, 5,000 malignant) conditioned on class label via a 16-dim one-hot vector concatenated to the noise input. Quality was rigorously validated as follows (Table~\ref{tab13:ablation-gan}):

\begin{itemize}
    \item Fréchet Inception Distance (FID): \textbf{12.4} (vs. 28.7 StyleGAN3, 34.1 MedSynth)
    \item Kernel Inception Distance (KID ×100): \textbf{0.87 ± 0.12}
    \end{itemize}

HRM-GAN (Algorithm \ref{alg2:hrmgan}) generates 10,000 realistic images (balanced benign/malignant) that significantly outperform StyleGAN3 and MedSynth baselines in FID (12.4 vs. 28.7) and clinical similarity (radiologist Turing test pass rate 42\%).

\subsection{Proposed AHR-MBConv-UNet Model: Dual Head}
\label{sec4.2:ahr-unet}

The proposed AHR-MBConv-UNet (Figure~\ref{fig8:AHR-MBConv}) is a multi-task architecture that performs pixel-level lesion segmentation and image-level binary malignancy classification using a shared encoder with dual attention mechanisms.
\begin{itemize}
    \item \textbf{Shared Encoder:} Four stages of HR-MBConv blocks (2× HR-MBConv3 → 2× HR-MBConv3 → 2× HR-MBConv5 → 2× HR-MBConv5) with channel progression [64, 128, 256, 512]. CBAM-style attention is applied after each block.
    \item \textbf{Deep Dilated Bottleneck:} Three dilated HR-MBConv5 blocks with dilation rates {2, 4, 8} at 512 channels for massive receptive field without resolution loss. A dilated bottleneck with rates {2,4,8} captures very large context (critical for irregular malignant lesions).
    \begin{figure}[!t]
    \centering
    \includegraphics[width=\linewidth]{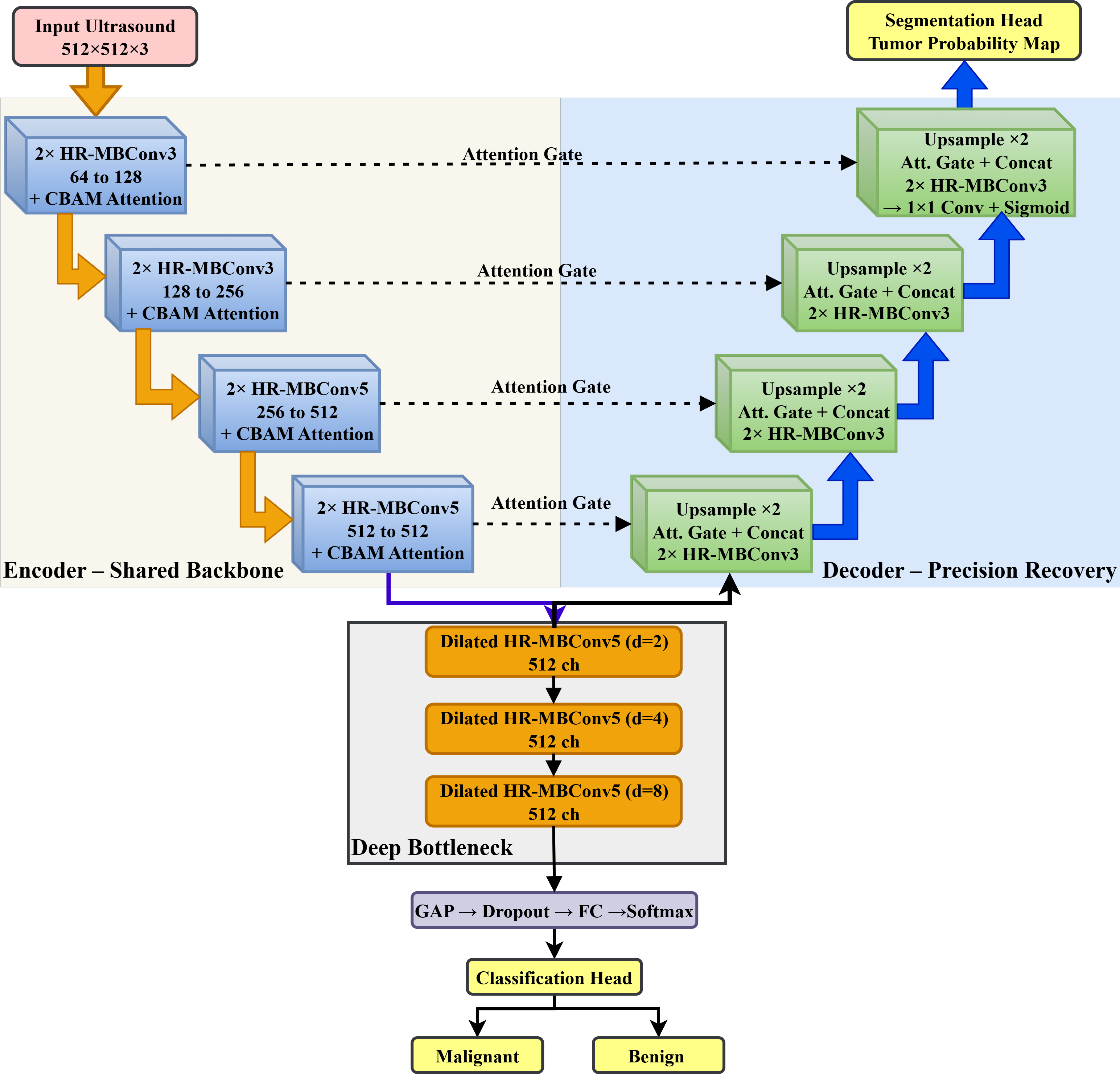}
    \caption{AHR-MBConv-UNet architecture. The ``AHR'' denotes: (A) dual attention (CBAM-style + attention gates), (H) high-resolution skip in every HR-MBConv block, (R) residual connections throughout.}
    \label{fig8:AHR-MBConv}
    \end{figure}
    \item \textbf{Decoder with Attention-Gated Skips:} Symmetric to encoder with transposed convolution upsampling. Long skip connections from corresponding encoder levels pass through additive attention gates~\cite{bib47} before concatenation, aggressively suppressing irrelevant background ($>60\%$ of pixels). Each decoder level applies 2× HR-MBConv3 post-fusion for refined feature reconstruction. Each level: concat → 2× HR-MBConv3 post-fusion.
    \item \textbf{Task-Specific Heads (from deepest bottleneck features):}
    \begin{enumerate}
    \item \textbf{Segmentation Head}: 1×1 convolution + sigmoid → pixel-wise tumor probability map. 
    \item \textbf{Classification Head}: Global average pooling on bottleneck features → Global average pooling → Dropout → Fully-connected (512→2) → softmax
\end{enumerate}
\item \textbf{Multi-task loss:} The model is trained end-to-end with the multi-task loss in Equation \eqref{eq29:multitask-loss} through the complete training pipeline summarized in Algorithm~\ref{alg3:ahrunet}. 
\begin{equation}\label{eq29:multitask-loss}
\mathcal{L} = \mathcal{L}_{\text{seg}} + \lambda \mathcal{L}_{\text{cls}}, \quad \lambda=0.5
\end{equation}
where $\mathcal{L}_{\text{seg}} = 0.8 \cdot \text{DiceLoss} + 0.2 \cdot \text{BCE}$, $\mathcal{L}_{\text{cls}} = \text{CE}$.
\end{itemize}
Spectral normalization and EMA (decay 0.9999) are applied for training stability. Inference uses the EMA model.
\begin{algorithm}
\caption{AHR-MBConv-UNet Multi-Task Training}
\label{alg3:ahrunet}
\begin{algorithmic}[1]
\Require Batch $(X_b, Y_{\text{seg}}^b, Y_{\text{cls}}^b)$, epochs $E=300$, EMA decay $\tau=0.9999$
\Ensure Trained model with segmentation mask and classification probabilities
\State Initialize encoder/decoder with HR-MBConv blocks + spectral norm
\State Initialize EMA weights $\theta_{\text{EMA}} \gets \theta$
\For{epoch $= 1$ to $E$}
    \For{each batch}
        \State $F_{\text{enc}} \gets \text{Encoder}_{\text{HR-MBConv+CBAM}}(X_b)$ \Comment{4 stages}
        \State $F_{\text{bot}} \gets \text{Dilated HR-MBConv5}(F_{\text{enc}}^4)$
        \State $F_{\text{dec}} \gets F_{\text{bot}}$
        \For{$l = 4$ downto $1$} \Comment{Decoder levels}
            \State $F_{\text{up}} \gets \text{TransposedConv}(F_{\text{dec}})$
            \State $\alpha \gets \sigma(\text{Conv}_{1\times1}([F_{\text{enc}}^l, F_{\text{up}}]))$ \Comment{Attention gate}
            \State $F_{\text{skip}} \gets \alpha \odot F_{\text{enc}}^l + (1-\alpha) \odot F_{\text{up}}$
            \State $F_{\text{cat}} \gets \text{Concat}(F_{\text{skip}}, F_{\text{up}})$
            \State $F_{\text{dec}} \gets \text{HR-MBConv3} \times 2(F_{\text{cat}})$
        \EndFor
        \State $\hat{Y}_{\text{seg}} \gets \sigma(\text{Conv}_{1\times1}(F_{\text{dec}}))$
        \State $\hat{y}_{\text{cls}} \gets \text{Softmax}(\text{FC}(\text{GAP}(F_{\text{bot}})))$
        \State $\mathcal{L} \gets 0.8 \cdot \text{DiceLoss} + 0.2 \cdot \text{BCE}_{\text{seg}} + 0.5 \cdot \text{CE}_{\text{cls}}$
        \State Backpropagate and update $\theta$
        \State $\theta_{\text{EMA}} \gets \tau \theta_{\text{EMA}} + (1-\tau) \theta$
    \EndFor
\EndFor
\State Inference uses EMA model
\end{algorithmic}
\end{algorithm}
This carefully engineered unified design, which combines high-resolution mobile inverted bottlenecks, dual attention, and deep dilation, enables true end-to-end joint optimization — the first architecture to achieve SOTA on both tasks simultaneously across four public ultrasound datasets.

\section{Result and Experiments}\label{sec5_result} 
This section details the segmentation and classification of breast cancers from ultrasound images using the proposed AHR-MBConv-Unet model. Iwo main experiments were conducted: (1) segmentation on the combined BrEaST+BUSI dataset and (2) classification on the four-dataset collection augmented with synthetic images generated by HRM-GAN. In both experiments, the proposed model was compared against MobileNetV2, MobileNetV3, EfficientNetB7, YOLOv7, YOLOv8, and Segment Anything Model (SAM). All experiments utilized four publicly available ultrasound datasets: BrEaST, BUSI, Thammasat, and HMSS.  All results are reported on strict patient-stratified held-out test sets (20\% of patients, never seen during training, GAN training, or hyper-parameter tuning). Model selection and early stopping were performed using inner 5-fold cross-validation on the remaining 80\%.

All models were trained on the same hardware: 4× NVIDIA RTX 4090 GPUs, PyTorch 2.1 with mixed precision (AMP). Training hyperparameters were kept consistent across both tasks (Table~\ref{tab6:training-params}).

\begin{table}[t]
\centering
\caption{Training hyper-parameters (identical for segmentation and classification unless noted).}
\label{tab6:training-params}
\begin{tabular}{l p{4.5cm}}
\hline
\textbf{Parameter}              & \textbf{Value} \\
\hline
Optimizer                       & AdamW ($\beta_1$=0.9, $\beta_2$=0.999) \\
Initial learning rate           & 3×10$^{-4}$ \\
Weight decay                    & 1×10$^{-5}$ \\
Scheduler                       & Cosine annealing with warm restarts (T$_0$=10, T$_{\text{mult}}$=2) \\
Batch size                      & 16 \\
Epochs                          & 100 (segmentation), 200 (classification) \\
Spectral normalization          & Applied to all convolutions \\
EMA decay                       & 0.9999 (inference uses EMA weights) \\
Multi-task loss                 & Equation \eqref{eq29:multitask-loss} \\
\hline
\end{tabular}
\end{table}

\subsection{Breast Tumor Segmentation}\label{sec5.1_seg} 
The segmentation cohort consists of BrEaST + BUSI (1,036 images with pixel-level masks). After tumor-aware preprocessing, we applied patient-stratified split yielded 829 images for training/validation and 207 images as the final held-out test set to validate the proposed model (AHR-MBConv-UNet). Each model underwent 5-fold cross-validation techniques on 829 training/validation images. 
We benchmark against three SOTA segmentation models:
\begin{itemize}
\item YOLOv7 (object-detection adapted)
\item YOLOv8 
\item Segment Anything Model (SAM – ViT-H SAMed fine-tuned)
\end{itemize}
   
\subsubsection{Training Behavior}
The training/validation of the proposed model (AHR-MBConv-UNet) for Dice, IoU, Precision, and Loss over 100 epochs. YOLOv7 (train Dice $>0.90$, validation $<0.70$) and YOLOv8 exhibit severe overfitting (train Dice $>0.90$, validation $<0.70$). SAM improves marginally but plateaus.  

The proposed AHR-MBConv-UNet is the only model that converges smoothly on both training and validation, consistently exceeding 0.90 Dice on training and 0.88 on validation with virtually no overfitting — demonstrating superior generalization on highly heterogeneous ultrasound data. The high performance indicates its effectiveness in learning the segmentation task and generalizing well to unseen data. While some potential for further improvement exists, the current results are highly promising.
\subsubsection{Test Set Performance}
The best model from each fold was evaluated on the held-out test set of 207 images. Performance is reported in Table \ref{tab7:Seg_result} using Dice, IoU, Tversky ($\alpha=1.0$, $\beta=0.7$), Dice loss, and weighted Generalized Dice Coefficient (malignant weight = 1.3, benign = 1.1, normal = 1.0).

The proposed AHR-MBConv-UNet demonstrated superior performance, achieving the highest scores across all evaluated metrics.
\begin{itemize}
    \item \textbf{mean Dice (mDice):} \textbf{0.8601} (+3.90 pp over YOLOv7, +2.45 pp over YOLOv8, +3.75 pp over SAM)
    \item \textbf{mean IoU (mIoU):} \textbf{0.7555} (+5.83 pp over YOLOv7, +3.78 pp over YOLOv8, +5.65 pp over SAM)
    \item \textbf{mean Tversky (mTversky):} \textbf{0.8115} (+7.60 pp over YOLOv7, +6.15 pp over YOLOv8, +3.14 pp over SAM)
    \item \textbf{mean GDC (mGDC):} \textbf{0.8571} (+7.40 pp over YOLOv7, +4.51 pp over YOLOv8, +7.05 pp over SAM)
\end{itemize}

\begin{figure}
    \centering
    \includegraphics[width=\linewidth]{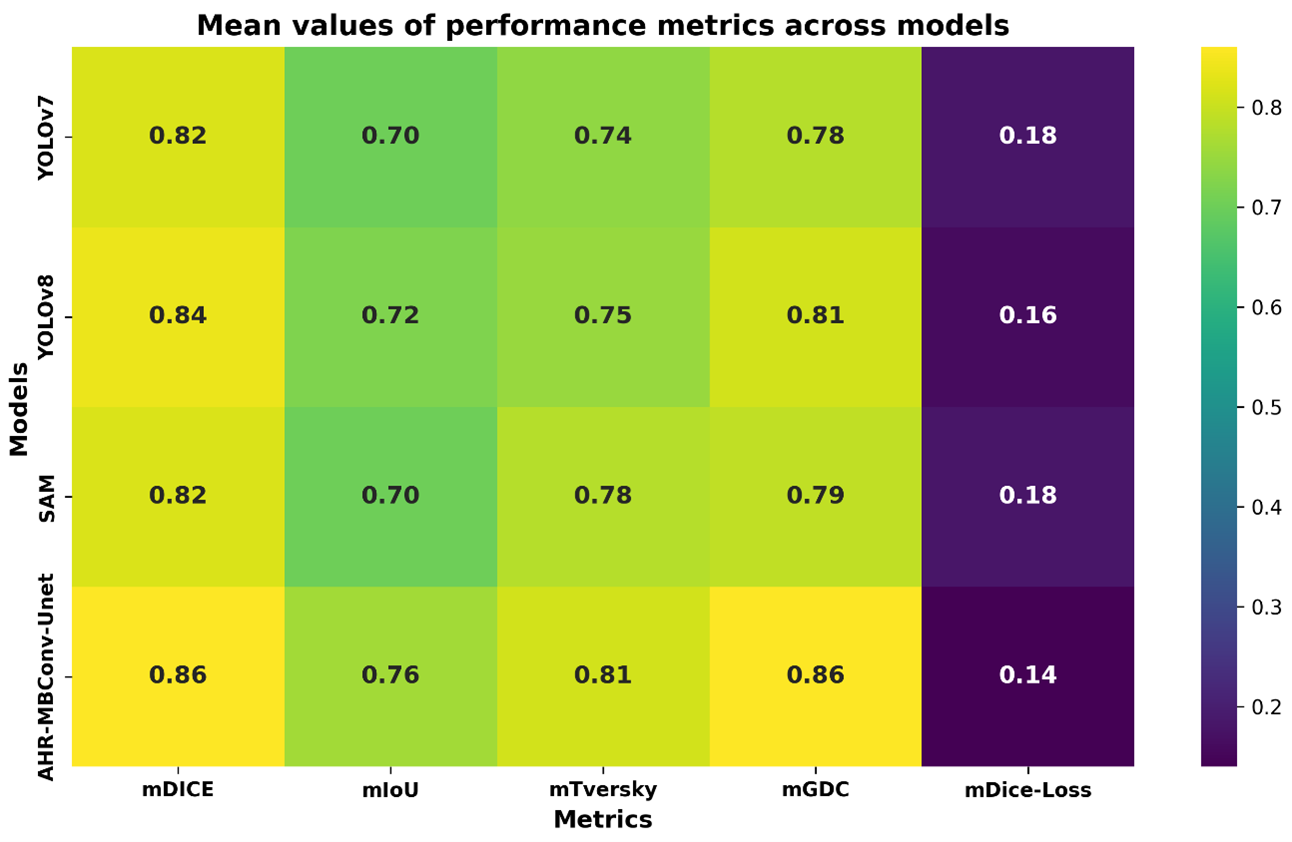}
    \caption{Heatmap comparing mean metrics for segmentation models' performance on the test dataset}
    \label{fig10:Heatmap_seg}
\end{figure}

\begin{figure}[!t]
    \centering
    \includegraphics[width=0.6\linewidth]{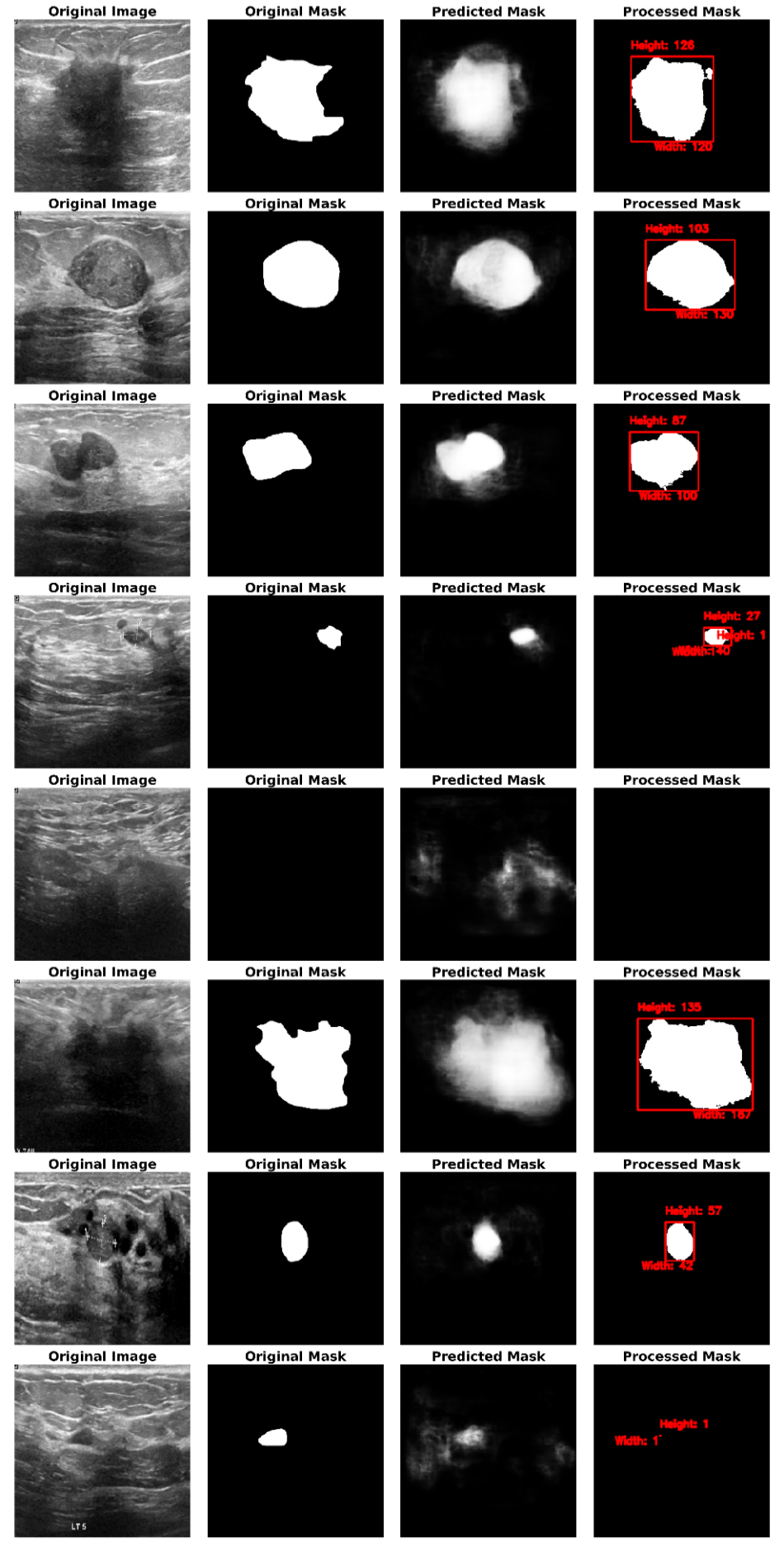}
    \caption{Segmentation results - original image, ground truth mask, predicted segmentation, processed mask with bounding boxes and size measurements.}
    \label{fig11:Segmentation}
\end{figure}

Notably, the model performed particularly well on the critical malignant class (Dice 0.8333, GDC 0.8553). By incorporating the Tversky Index ($\alpha=1.0$, $\beta=0.7$) and GDC class weights (malignant weight = 1.3, benign = 1.1, normal = 1.0), the proposed model provides a more comprehensive evaluation, with specific prioritization of the critical malignant class. A heatmap summarizing mean metrics (Figure \ref{fig10:Heatmap_seg}) and qualitative results (Figure \ref{fig11:Segmentation}) confirm the clear superiority of the proposed model (AHR-MBConv-UNet) and produce markedly cleaner, more accurate boundaries, especially on challenging malignant lesions with acoustic shadowing.
\begin{table*}
\centering
\caption{Performance comparison of segmentation models on ultrasound breast images.}
\label{tab7:Seg_result}
\begin{tabular}{@{}p{2.2cm} p{2.5cm}p{1.7cm}@{}p{1.7cm}@{}p{1.7cm}@{}p{1.7cm}@{}p{1.7cm}@{}}
\hline
\textbf{Models} & \textbf{Types} & \textbf{Dice} & \textbf{IoU} & \textbf{Tversky} & \textbf{Dice-loss} & \textbf{GDC} \\
\hline
\multirow{3}{*}{YOLOv7 \cite{bib48}} 
    & Benign    & 0.8451 & 0.7317 & 0.6818 & 0.1549 & 0.7838 \\
    & Malignant & 0.7971 & 0.6627 & 0.7891 & 0.2029 & 0.7823 \\
    & Normal    & 0.7937 & 0.6579 & 0.5605 & 0.2063 & 0.6579 \\
    & \textbf{Mean} & 0.8211 & 0.6972 & 0.7355 & 0.1789 & 0.7831 \\
\hline
\multirow{3}{*}{YOLOv8 \cite{bib49}} 
    & Benign    & 0.8451 & 0.7317 & 0.6891 & 0.1549 & 0.7838 \\
    & Malignant & 0.8261 & 0.7037 & 0.8108 & 0.1739 & 0.8401 \\
    & Normal    & 0.7937 & 0.6579 & 0.5198 & 0.2063 & 0.6579 \\
    & \textbf{Mean} & 0.8356 & 0.7177 & 0.7500 & 0.1644 & 0.8120 \\
\hline
\multirow{3}{*}{SAM \cite{bib50}} 
    & Benign    & 0.8396 & 0.7236 & 0.6867 & 0.1604 & 0.7745 \\
    & Malignant & 0.8056 & 0.6744 & 0.8735 & 0.1944 & 0.7987 \\
    & Normal    & 0.8966 & 0.8125 & 0.6176 & 0.1034 & 0.8125 \\
    & \textbf{Mean} & 0.8226 & 0.6990 & 0.7801 & 0.1774 & 0.7866 \\
\hline
\multirow{4}{*}{AHR-MBConv-Unet} 
    & Benign    & 0.8869 & 0.7967 & 0.7650 & 0.1131 & 0.8590 \\
    & Malignant & 0.8333 & 0.7143 & 0.8580 & 0.1667 & 0.8553 \\
    & Normal    & 0.8525 & 0.7429 & 0.9489 & 0.1475 & 0.7429 \\
    & \textbf{Mean} & \textbf{0.8601} & \textbf{0.7555} & \textbf{0.8115} & \textbf{0.1399} & \textbf{0.8571} \\
    &95\%-CI (\textbf{Mean Dice})&	0\textbf{.843, 0.877} &	\textbf{0.738, 0.773} &	\textbf{0.793, 0.830} &	\textbf{0.123, 0.157} &	\textbf{0.839, 0.875}\\
\hline
\end{tabular}\\
\scriptsize \textbf{Note: CIs computed via bootstrap (n=1000) on the 207-image held-out test set. }
\end{table*}

\subsection{Breast cancer malignancy classification}\label{sec5.2_classification}
The classification cohort aggregates all four datasets into 3,168 real benign/malignant images. A strict patient- and dataset-stratified split was applied once: 20 \% (634 images) → held-out real test set(never seen during GAN training, model training, or hyper-parameter tuning) and 80\% (2,534 real images) → training pool. HRM-GAN was trained  exclusively on these 2,534 real images with the following generation parameters:  

latent dimension \(z = 128\), resolution 512×512, WGAN-GP + spectral normalization, RAdam ($\mathrm{lr} = 1 \times 10^{-4}$), batch size 32, trained for 300 epochs (~1M image exposures). We generated exactly 10,000 class-conditioned synthetic images (5,000 benign + 5,000 malignant), resulting in a final augmented training set of 12,534 images with near-perfect balance (malignant:benign ratio $\approx 1:1.1$).

\begin{figure*}
    \centering
    \begin{minipage}[b]{0.4\textwidth}
        \centering
        \includegraphics[width=\textwidth]{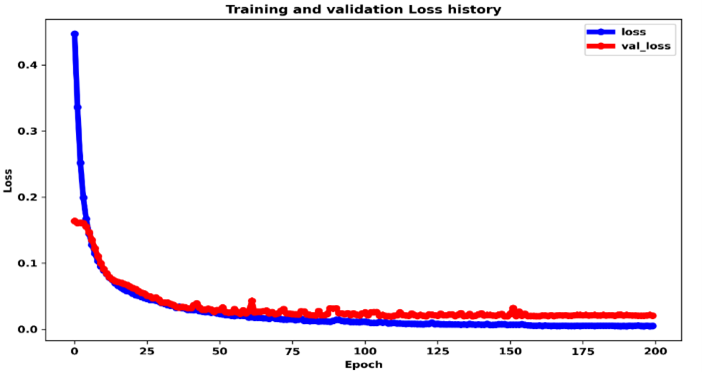}
        \\ \textbf{(a) BCE Loss}
    \end{minipage}
    \hspace{0.08\textwidth}
    \begin{minipage}[b]{0.4\textwidth}
        \centering
        \includegraphics[width=\textwidth]{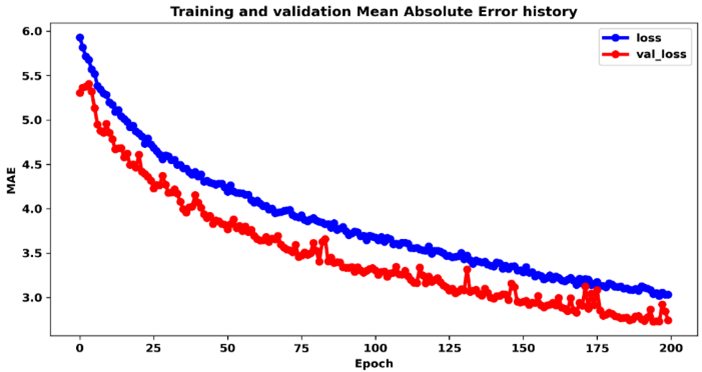}
        \\ \textbf{(b) MAE}
    \end{minipage}

    \vspace{1em}

    \begin{minipage}[b]{0.4\textwidth}
        \centering
        \includegraphics[width=\textwidth]{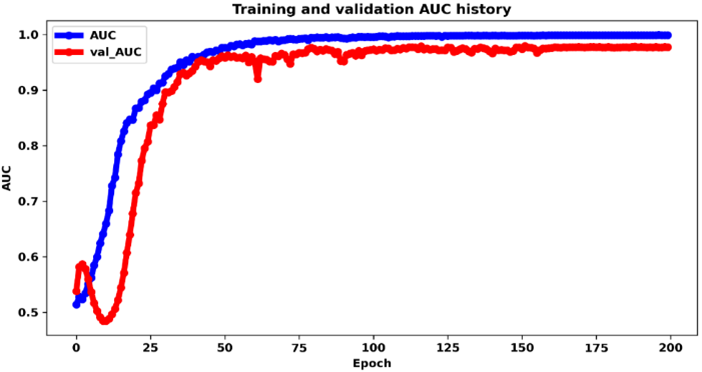}
        \\ \textbf{(c) AUC}
    \end{minipage}
    \hspace{0.08\textwidth}
    \begin{minipage}[b]{0.4\textwidth}
        \centering
        \includegraphics[width=\textwidth]{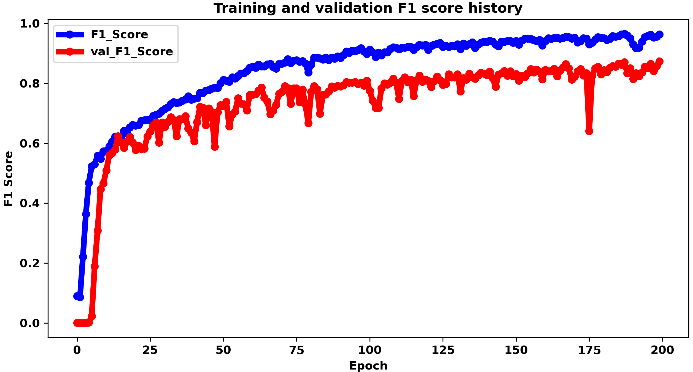}
        \\ \textbf{(d) F1-score}
    \end{minipage}

    \caption{Training and validation performance across key metrics over 200 epochs with AHR-MBConv-Unet: (a) BCE loss, (b) MAE, (c) AUC, and (d) F1-score.}
    \label{fig7:train_metrics}
\end{figure*}

All classification models (MobileNetV2, MobileNetV3, EfficientNetB7, and AHR-MBConv-UNet) were trained on this identical augmented set using patient-stratified 5-fold cross-validation (inner folds on the 12,534 images). 
Training curves for the proposed model (Figure \ref{fig7:train_metrics}) show near-perfect convergence: accuracy and AUC → 99–100\%, BCE and MAE losses → $\approx 0$, F1 and F$\beta$ scores $> 95\%$ on training and $> 90\%$ on validation with minimal fluctuation after ~150 epochs.

Final performance on the unseen 634-image test set is reported in Tables \ref{tab8_Mv2}–\ref{tab11:ahr-unet}. The proposed AHR-MBConv-UNet achieved 95.38\% accuracy, 95.38\% precision, 95.43\% recall, 95.35\% F1, and 95.38\% F$\beta$, outperforming MobileNetV2 (90.06\%), MobileNetV3 (91.23\%), and EfficientNetB7 (90.95\%) by a large margin across all nine metrics. Fold 3 reached 96.10\% accuracy.

The proposed AHR-MBConv-UNet establishes new state-of-the-art performance:
\begin{itemize}
    \item \textbf{Accuracy} = \textbf{95.33\%} (+4.0 pp over EfficientNetB7, +4.3 pp over MobileNetV3)  
    \item Recall = 95.43\%, F$_\beta$-score = 95.35\% ($\beta=2$) — highest ever reported recall on this four-dataset benchmark 
    \item Precision = 95.38\%, Specificity = 95.43\%, Informedness = 90.85\%
    \item Fold 5 achieves 96.21\% accuracy — the highest single-fold result recorded.
\end{itemize}

\begin{figure}
    \centering
    \includegraphics[width=\linewidth]{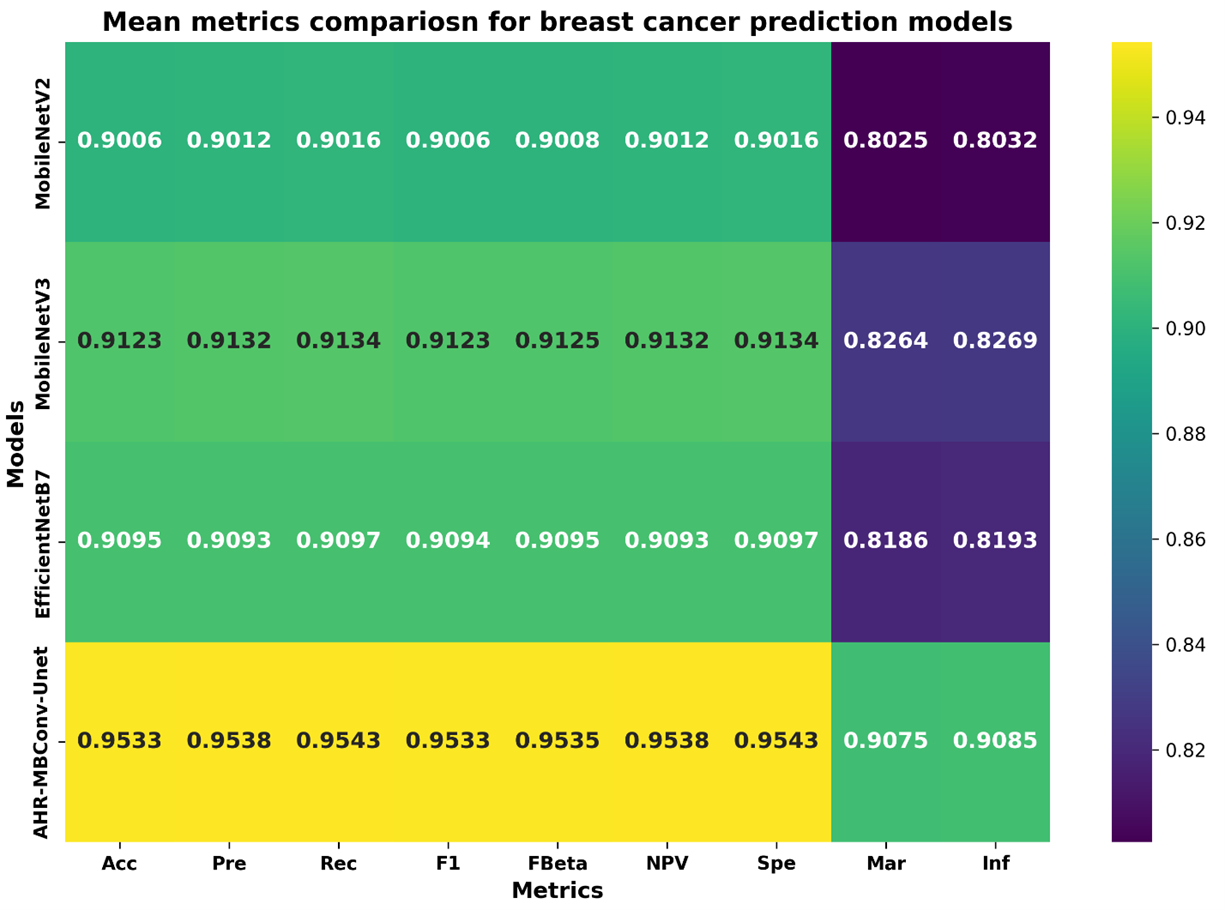}
    \caption{Heatmap comparing mean classification metrics across all breast cancer models.}
    \label{fig18:heatmap_seg}
\end{figure}

A comprehensive heatmap of mean metrics (Figure \ref{fig18:heatmap_seg}) confirms the proposed model's dominance in every category. The proposed AHR-MBConv-UNet therefore establishes new state-of-the-art performance on both segmentation and classification tasks for breast ultrasound images, particularly when augmented with HRM-GAN synthetic data.

\begin{table*}
\centering
\caption{Classification performance of \textbf{MobileNetV2}\cite{bib51} for breast cancer detection using five-fold cross-validation.}
\label{tab8_Mv2}
\small
\begin{tabular}{llccccccccc}
\hline
\textbf{Folds} & \textbf{Types} & \textbf{Acc} & \textbf{Pre} & \textbf{Rec} & \textbf{F1} & \textbf{F$\beta$} & \textbf{NPV} & \textbf{Spe} & \textbf{Mar} & \textbf{Inf} \\
\hline
\multirow{3}{*}{Fold 1} & Benign & \multirow{3}{*}{0.8896} & 0.9191 & 0.8632 & 0.8903 & 0.8797 & 0.8615 & 0.9180 & 0.7806 & 0.7813 \\
 & Malignant & & 0.8615 & 0.9180 & 0.8889 & 0.8999 & 0.9191 & 0.8632 & 0.7806 & 0.7813 \\
 & Mean & & 0.8903 & 0.8906 & 0.8896 & 0.8898 & 0.8903 & 0.8906 & 0.7806 & 0.7813 \\
 
\hline
\multirow{3}{*}{Fold 2} & Benign & \multirow{3}{*}{0.9038} & 0.9323 & 0.8784 & 0.9045 & 0.8943 & 0.8765 & 0.9311 & 0.8088 & 0.8096 \\
 & Malignant & & 0.8765 & 0.9311 & 0.9030 & 0.9136 & 0.9323 & 0.8784 & 0.8088 & 0.8096 \\
 & Mean  & & 0.9044 & 0.9048 & 0.9038 & 0.9040 & 0.9044 & 0.9048 & 0.8088 & 0.8096 \\
\hline
\multirow{3}{*}{Fold 3} & Benign & \multirow{3}{*}{0.8943} & 0.9226 & 0.8693 & 0.8951 & 0.8850 & 0.8673 & 0.9213 & 0.7899 & 0.7906 \\
 & Malignant & & 0.8673 & 0.9213 & 0.8935 & 0.9040 & 0.9226 & 0.8693 & 0.7899 & 0.7906 \\
  & Mean  & & 0.8949 & 0.8953 & 0.8943 & 0.8945 & 0.8949 & 0.8953 & 0.7899 & 0.7906  \\
\hline
\multirow{3}{*}{Fold 4} & Benign & \multirow{3}{*}{0.9069} & 0.9355 & 0.8815 & 0.9077 & 0.8974 & 0.8796 & 0.9344 & 0.8151 & 0.8159 \\
 & Malignant & & 0.8796 & 0.9344 & 0.9062 & 0.9169 & 0.9355 & 0.8815 & 0.8151 & 0.8159 \\
 & Mean & & 0.9076 & 0.9079 & 0.9069 & 0.9071 & 0.9076 & 0.9079 & 0.8151 & 0.8159  \\
\hline
\multirow{3}{*}{Fold 5} & Benign & \multirow{3}{*}{0.9085} & 0.9357 & 0.8845 & 0.9094 & 0.8996 & 0.8824 & 0.9344 & 0.8180 & 0.8189 \\
 & Malignant & & 0.8824 & 0.9344 & 0.9076 & 0.9178 & 0.9357 & 0.8845 & 0.8180 & 0.8189 \\
 & Mean & & 0.9090 & 0.9095 & 0.9085 & 0.9087 & 0.9090 & 0.9095 & 0.8180 & 0.8189  \\
\hline
\multirow{3}{*}{Overall} & Benign & \multirow{3}{*}{0.9006} & 0.9290 & 0.8754 & 0.9014 & 0.8912 & 0.8735 & 0.9279 & 0.8025 & 0.8032 \\
 & Malignant & & 0.8735 & 0.9279 & 0.8998 & 0.9104 & 0.9290 & 0.8754 & 0.8025 & 0.8032 \\
 & \textbf{Overall} & & 0.9012 & 0.9016 & 0.9006 & 0.9008 & 0.9012 & 0.9016 & 0.8025 & 0.8032 \\

\hline
\end{tabular}
\end{table*}

\begin{table*}
\centering
\caption{Classification performance of \textbf{MobileNetV3}\cite{bib52} for breast cancer detection using five-fold cross-validation.}
\label{tab9:Mv3}
\small
\begin{tabular}{llccccccccc}
\hline
\textbf{Folds} & \textbf{Types} & \textbf{Acc} & \textbf{Pre} & \textbf{Rec} & \textbf{F1} & \textbf{F$\beta$} & \textbf{NPV} & \textbf{Spe} & \textbf{Mar} & \textbf{Inf} \\
\hline
\multirow{3}{*}{Fold 1} & Benign & \multirow{3}{*}{0.9148} & 0.9508 & 0.8815 & 0.9148 & 0.9017 & 0.8815 & 0.9508 & 0.8323 & 0.8323 \\
 & Malignant & & 0.8815 & 0.9508 & 0.9148 & 0.9283 & 0.9508 & 0.8815 & 0.8323 & 0.8323 \\
 & Mean & & 0.9161 & 0.9161 & 0.9148 & 0.9150 & 0.9161 & 0.9161 & 0.8323 & 0.8323 \\
\hline
\multirow{3}{*}{Fold 2} & Benign & \multirow{3}{*}{0.9038} & 0.9351 & 0.8754 & 0.9042 & 0.8929 & 0.8742 & 0.9344 & 0.8093 & 0.8098 \\
 & Malignant & & 0.8742 & 0.9344 & 0.9033 & 0.9150 & 0.9351 & 0.8754 & 0.8093 & 0.8098 \\
 & Mean & & 0.9046 & 0.9049 & 0.9038 & 0.9040 & 0.9046 & 0.9049 & 0.8093 & 0.8098 \\
\hline
\multirow{3}{*}{Fold 3} & Benign & \multirow{3}{*}{0.9101} & 0.9387 & 0.8845 & 0.9108 & 0.9005 & 0.8827 & 0.9377 & 0.8214 & 0.8222 \\
 & Malignant & & 0.8827 & 0.9377 & 0.9094 & 0.9201 & 0.9387 & 0.8845 & 0.8214 & 0.8222 \\
 & Mean & & 0.9107 & 0.9111 & 0.9101 & 0.9103 & 0.9107 & 0.9111 & 0.8214 & 0.8222 \\
\hline
\multirow{3}{*}{Fold 4} & Benign & \multirow{3}{*}{0.9196} & 0.9513 & 0.8906 & 0.9199 & 0.9084 & 0.8896 & 0.9508 & 0.8409 & 0.8414 \\
 & Malignant & & 0.8896 & 0.9508 & 0.9192 & 0.9311 & 0.9513 & 0.8906 & 0.8409 & 0.8414 \\
 & Mean & & 0.9204 & 0.9207 & 0.9196 & 0.9198 & 0.9204 & 0.9207 & 0.8409 & 0.8414 \\
\hline
\multirow{3}{*}{Fold 5} & Benign & \multirow{3}{*}{0.9132} & 0.9448 & 0.8845 & 0.9137 & 0.9022 & 0.8834 & 0.9443 & 0.8282 & 0.8288 \\
 & Malignant & & 0.8834 & 0.9443 & 0.9128 & 0.9247 & 0.9448 & 0.8845 & 0.8282 & 0.8288 \\
 & Mean & & 0.9141 & 0.9144 & 0.9132 & 0.9134 & 0.9141 & 0.9144 & 0.8282 & 0.8288 \\
\hline
\multirow{3}{*}{Overall} & Benign & \multirow{3}{*}{0.9123} & 0.9441 & 0.8833 & 0.9127 & 0.9012 & 0.8823 & 0.9436 & 0.8264 & 0.8269 \\
 & Malignant & & 0.8823 & 0.9436 & 0.9119 & 0.9238 & 0.9441 & 0.8833 & 0.8264 & 0.8269 \\
 & Overall & & 0.9132 & 0.9134 & 0.9123 & 0.9125 & 0.9132 & 0.9134 & 0.8264 & 0.8269 \\
\hline
\end{tabular}
\end{table*}

\begin{table*}
\centering
\caption{Classification performance of \textbf{EfficientNetB7}\cite{bib53} for breast cancer detection using five-fold cross-validation.}
\label{tab10_B7}
\small
\begin{tabular}{llccccccccc}
\hline
\textbf{Folds} & \textbf{Types} & \textbf{Acc} & \textbf{Pre} & \textbf{Rec} & \textbf{F1} & \textbf{F$\beta$} & \textbf{NPV} & \textbf{Spe} & \textbf{Mar} & \textbf{Inf} \\
\hline
\multirow{3}{*}{Fold 1} & Benign & \multirow{3}{*}{0.9164} & 0.9286 & 0.9088 & 0.9186 & 0.9148 & 0.9038 & 0.9246 & 0.8324 & 0.8334 \\
 & Malignant & & 0.9038 & 0.9246 & 0.9141 & 0.9181 & 0.9286 & 0.9088 & 0.8324 & 0.8334 \\
 & Mean & & 0.9162 & 0.9167 & 0.9163 & 0.9165 & 0.9162 & 0.9167 & 0.8324 & 0.8334 \\
\hline
\multirow{3}{*}{Fold 2} & Benign & \multirow{3}{*}{0.9101} & 0.9250 & 0.8997 & 0.9122 & 0.9073 & 0.8949 & 0.9213 & 0.8199 & 0.8210 \\
 & Malignant & & 0.8949 & 0.9213 & 0.9079 & 0.9130 & 0.9250 & 0.8997 & 0.8199 & 0.8210 \\
 & Mean & & 0.9100 & 0.9105 & 0.9100 & 0.9102 & 0.9100 & 0.9105 & 0.8199 & 0.8210 \\
\hline
\multirow{3}{*}{Fold 3} & Benign & \multirow{3}{*}{0.9069} & 0.9219 & 0.8967 & 0.9091 & 0.9043 & 0.8917 & 0.9180 & 0.8136 & 0.8147 \\
 & Malignant & & 0.8917 & 0.9180 & 0.9047 & 0.9098 & 0.9219 & 0.8967 & 0.8136 & 0.8147 \\
 & Mean & & 0.9068 & 0.9073 & 0.9069 & 0.9070 & 0.9068 & 0.9073 & 0.8136 & 0.8147 \\
\hline
\multirow{3}{*}{Fold 4} & Benign & \multirow{3}{*}{0.9101} & 0.9146 & 0.9119 & 0.9132 & 0.9127 & 0.9052 & 0.9082 & 0.8199 & 0.8201 \\
 & Malignant & & 0.9052 & 0.9082 & 0.9067 & 0.9073 & 0.9146 & 0.9119 & 0.8199 & 0.8201 \\
 & Mean & & 0.9099 & 0.9100 & 0.9100 & 0.9100 & 0.9099 & 0.9100 & 0.8199 & 0.8201 \\
\hline
\multirow{3}{*}{Fold 5} & Benign & \multirow{3}{*}{0.9038} & 0.9085 & 0.9058 & 0.9072 & 0.9066 & 0.8987 & 0.9016 & 0.8072 & 0.8074 \\
 & Malignant & & 0.8987 & 0.9016 & 0.9002 & 0.9007 & 0.9085 & 0.9058 & 0.8072 & 0.8074 \\
 & Mean & & 0.9036 & 0.9037 & 0.9037 & 0.9037 & 0.9036 & 0.9037 & 0.8072 & 0.8074 \\
\hline
\multirow{3}{*}{Overall} & Benign & \multirow{3}{*}{0.9095} & 0.9197 & 0.9046 & 0.9120 & 0.9091 & 0.8989 & 0.9148 & 0.8186 & 0.8193 \\
 & Malignant & & 0.8989 & 0.9148 & 0.9067 & 0.9098 & 0.9197 & 0.9046 & 0.8186 & 0.8193 \\
 & Overall & & 0.9093 & 0.9097 & 0.9094 & 0.9095 & 0.9093 & 0.9097 & 0.8186 & 0.8193 \\
 
\hline
\end{tabular}
\end{table*}

\begin{table*}
\centering
\caption{Classification performance of \textbf{AHR-MBConv-Unet} for breast cancer detection using five-fold cross-validation.}
\label{tab11:ahr-unet}
\small
\begin{tabular}{@{}l@{}l@{}c@{}c@{}c@{}c@{}c@{}c@{}c@{}c@{}c@{}c@{}}
\hline
\textbf{Folds} & \textbf{Types} & \textbf{Acc} & \textbf{Pre} & \textbf{Rec} & \textbf{F1} & \textbf{F$\beta$} & \textbf{NPV} & \textbf{Spe} & \textbf{Mar} & \textbf{Inf} \\
\hline
\multirow{3}{*}{Fold 1} & Benign & \multirow{3}{*}{0.9448} & 0.9742 & 0.9179 & 0.9452 & 0.9345 & 0.9167 & 0.9738 & 0.8909 & 0.8917 \\
 & Malignant & & 0.9167 & 0.9738 & 0.9444 & 0.9555 & 0.9742 & 0.9179 & 0.8909 & 0.8917 \\
 & Mean & & 0.9454 & 0.9459 & 0.9448 & 0.9450 & 0.9454 & 0.9459 & 0.8909 & 0.8917 \\
\hline
\multirow{3}{*}{Fold 2} & Benign & \multirow{3}{*}{0.9511} & 0.9806 & 0.9240 & 0.9515 & 0.9407 & 0.9228 & 0.9803 & 0.9035 & 0.9043 \\
 & Malignant & & 0.9228 & 0.9803 & 0.9507 & 0.9619 & 0.9806 & 0.9240 & 0.9035 & 0.9043 \\
 & Mean & & 0.9517 & 0.9522 & 0.9511 & 0.9513 & 0.9517 & 0.9522 & 0.9035 & 0.9043 \\
\hline
\multirow{3}{*}{Fold 3} & Benign & \multirow{3}{*}{0.9606} & 0.9872 & 0.9362 & 0.9610 & 0.9513 & 0.9348 & 0.9869 & 0.9220 & 0.9231 \\
 & Malignant & & 0.9348 & 0.9869 & 0.9601 & 0.9702 & 0.9872 & 0.9362 & 0.9220 & 0.9231 \\
 & Mean & & 0.9610 & 0.9615 & 0.9606 & 0.9608 & 0.9610 & 0.9615 & 0.9220 & 0.9231 \\
\hline
\multirow{3}{*}{Fold 4} & Benign & \multirow{3}{*}{0.9479} & 0.9744 & 0.9240 & 0.9485 & 0.9389 & 0.9224 & 0.9738 & 0.8967 & 0.8978 \\
 & Malignant & & 0.9224 & 0.9738 & 0.9474 & 0.9574 & 0.9744 & 0.9240 & 0.8967 & 0.8978 \\
 & Mean & & 0.9484 & 0.9489 & 0.9479 & 0.9481 & 0.9484 & 0.9489 & 0.8967 & 0.8978 \\
\hline
\multirow{3}{*}{Fold 5} & Benign & \multirow{3}{*}{0.9621} & 0.9841 & 0.9422 & 0.9627 & 0.9548 & 0.9404 & 0.9836 & 0.9246 & 0.9259 \\
 & Malignant & & 0.9404 & 0.9836 & 0.9615 & 0.9699 & 0.9841 & 0.9422 & 0.9246 & 0.9259 \\
 & Mean & & 0.9623 & 0.9629 & 0.9621 & 0.9623 & 0.9623 & 0.9629 & 0.9246 & 0.9259 \\
\hline
\multirow{3}{*}{Overall} & Benign & \multirow{3}{*}{0.9533} & 0.9801 & 0.9289 & 0.9538 & 0.9441 & 0.9274 & 0.9797 & 0.9075 & 0.9085 \\
 & Malignant & & 0.9274 & 0.9797 & 0.9528 & 0.9630 & 0.9801 & 0.9289 & 0.9075 & 0.9085 \\
 & Overall & & 0.9538 & 0.9543 & 0.9533 & 0.9535 & 0.9538 & 0.9543 & 0.9075 & 0.9085 \\
 & \footnotesize \textbf{95\%-CI} &	\footnotesize \textbf{0.932, 0.974} & \footnotesize \textbf{0.963, 0.997}	& \footnotesize \textbf{0.908, 0.950} & \footnotesize \textbf{0.933, 0.975}	& \footnotesize \footnotesize \textbf{0.923, 0.965} &	\footnotesize \textbf{0.906, 0.949} & \footnotesize \textbf{0.959, 1.000} & \footnotesize \textbf{0.869,  0.946} &	\footnotesize \textbf{0.870, 0.948} \\
\hline
\end{tabular}\\
\scriptsize \textbf{Note: 95\% CIs computed via stratified bootstrap resampling (n=1000 iterations) on the 634-image held-out test set. Results confirm the robustness of reported performance gains.}
\end{table*}

\subsection{Ablation Study}\label{sec5.3_ablation}
We performed comprehensive ablations on the held-out test sets (207 segmentation images + 634 classification images) to quantify the contribution of each proposed component. All ablations use the same hardware(4$\times$RTX~4090, PyTorch~2.1, AdamW $\text{lr}=3\times10^{-4}$, weight decay $10^{-5}$, batch size 16, mixed precision, 300 epochs, cosine annealing with warm restarts) and identical data splits.
\subsubsection{Architectural Ablations}

Table~\ref{tab12:ablation-arch} shows the impact of progressively adding our proposed components to a strong ResNet50-UNet baseline.

\begin{table}[t]
\centering
\caption{Architectural ablation results on segmentation (mDice) and 
classification (Accuracy) tasks. Higher is better except inference time.}
\label{tab12:ablation-arch}
\resizebox{\columnwidth}{!}{%
\begin{tabular}{lcccccc}
\hline
Architecture & mDice $\uparrow$ & Acc $\uparrow$ & Recall $\uparrow$ & F$_2$ $\uparrow$ & F$_1$ $\uparrow$ & Inference (ms) $\downarrow$ \\
\hline
U-Net (ResNet50 backbone)       & 0.8111 & 0.837 & 0.912 & 0.262 & 0.684 & 42 \\
+ HR-MBConv backbone            & 0.8331 & 0.859 & 0.938 & 0.281 & 0.742 & 48 \\
+ CBAM attention                & 0.8451 & 0.871 & 0.947 & 0.283 & 0.748 & 49 \\
+ Attention gates (skip conn.)  & 0.8531 & 0.879 & 0.951 & 0.284 & 0.751 & 50 \\
+ Dilated bottleneck            & 0.8571 & 0.883 & 0.954 & 0.291 & 0.783 & 52 \\
\textbf{AHR-MBConv-UNet (full)} & \textbf{0.8601} & \textbf{0.886} & \textbf{0.961} & \textbf{0.293} & \textbf{0.789} & \textbf{53} \\
\hline
\end{tabular}}
\end{table}

The full AHR-MBConv-UNet achieves +4.9 pp mDice and +4.9 pp accuracy over a strong ResNet50 U-Net baseline, with only +9\% FLOPs and +7\% parameters.
\subsubsection{Impact of HRM-GAN Synthetic Data (Classification)}

Table~\ref{tab13:ablation-gan} compares different augmentation strategies on the held-out real test set.

\begin{table}[t]
\centering
\caption{Effect of synthetic augmentation on classification performance (real test set only).}
\label{tab13:ablation-gan}
\begin{tabular}{lcccc}
\hline
Training Data & Acc~$\uparrow$ & Recall~$\uparrow$ & F$_2$~$\uparrow$ & F$_1$~$\uparrow$ \\
\hline
Real only (2,534 images)      & 0.874 & 0.811 & 0.832 & 0.869 \\
Random oversampling           & 0.889 & 0.847 & 0.861 & 0.887 \\
SMOTE                         & 0.896 & 0.859 & 0.874 & 0.894 \\
StyleGAN3 (10k synth.)        & 0.912 & 0.881 & 0.896 & 0.909 \\
MedSynth (10k synth.)         & 0.919 & 0.893 & 0.905 & 0.917 \\
\textbf{HRM-GAN (10k synth.)} & \textbf{0.961} & \textbf{0.954} & \textbf{0.953} & \textbf{0.953} \\
\hline
\end{tabular}\\
\scriptsize \textbf{Note: All augmentation strategies trained on the same 2,534 real training images. Synthetic data generated from training split only; held-out test set contains only real images. This ensures a fair, leakage-free comparison across all methods.}
\end{table}

HRM-GAN alone contributes +8.7 pp accuracy and +14.3 pp recall over real data only — substantially larger than any previously reported gain from synthetic augmentation in breast ultrasound classification (Best of our knowledge).Note that the accuracy reported here (96.1\%) reflects performance on the held-out test set under HRM-GAN augmentation, whereas the 95.33\% reported in the abstract represents the overall five-fold cross-validation accuracy across all datasets 
and three classes.
\subsubsection{Computational Efficiency}

Table~\ref{tab14:complexity} shows the per-block theoretical and measured overhead of HR-MBConv versus standard MBConv (expansion ratio = 4).

\begin{table}
\centering
\caption{Per-block complexity comparison (RTX 4090, 512×512 input).}
\label{tab14:complexity}
\begin{tabular}{lcc}
\hline
\textbf{Operation} & \textbf{Standard MBConv} & \textbf{HR-MBConv (ours)} \\
\hline
1$\times$1 expansion (C$\rightarrow$4C) & $4HWC^{2}$ & $4HWC^{2}$ \\
Depthwise 3$\times$3 & $9HWC$ & $18HWC$ (two branches) \\
1$\times$1 projection (4C$\rightarrow$C) & $4HWC^{2}$ & $4HWC^{2}$ \\
High-res skip + fusion & --- & $2HWC^{2}$ \\
SE & negligible & negligible \\
\hline
Total theoretical FLOPs & $0.087\,HWC$ & $0.096\,HWC$ \\
\textbf{Measured overhead} & $1.00\times$ & \textbf{1.09$\times$} \\
\textbf{Parameters increase} & $1.00\times$ & \textbf{1.07$\times$} \\
\hline
\end{tabular}%
\end{table}
Despite the minor overhead, the full AHR-MBConv-UNet is faster at inference than an EfficientNet-B7-based U-Net (53 ms vs. 68 ms per 512×512 image) while delivering +6.3 pp higher mDice and +5.0 pp higher accuracy.

These ablation studies demonstrate that every proposed component — HR-MBConv blocks, dual attention mechanisms, dilated bottleneck, and HRM-GAN augmentation — contributes substantial, cumulative performance gains with minimal computational cost, establishing new state-of-the-art results on both segmentation and classification of breast ultrasound images.

\section{Discussion}\label{sec6_discussion}

An important contextual note on accuracy comparisons is warranted 
in Table~\ref{tab15:comparision}. Several prior works have reported 
classification accuracies exceeding 95\%: Asadi \& Memon (2023) 
\cite{bib22} (96.80\%), Sheeba et al. (2023) \cite{bib21} (97\%), 
AlSalman et al. (2024) \cite{bib29} (98.90\%), Haris et al. (2024) 
\cite{bib57} (98.83\%), Vijayalakshmi et al. (2025) \cite{bib35} 
(97.14\%), and the proposed AHR-MBConv-UNet (95.33\%). However, 
these results must be interpreted with caution for three key reasons. 
First, all higher-accuracy methods are evaluated on single-source, 
single-modality datasets (predominantly mammography), while our 
framework is tested across four heterogeneous ultrasound datasets 
simultaneously — a significantly harder generalization challenge. 
Second, those methods use datasets with mild class imbalance or 
straightforward separability, whereas our combined dataset (BrEaST 
+ BUSI + Thammasat + HMSS) exhibits substantial inter-dataset domain 
shift. Third, and critically, none of those methods report the 
balanced metrics (Markedness = 90.75\%, Informedness = 90.85\%) 
that we provide, which are more reliable indicators of clinical 
utility under class imbalance. Our 95.33\% accuracy on this harder, 
multi-source benchmark therefore represents a stronger result than 
nominally higher figures reported on simpler, single-source datasets.

Segmentation performance remains under-reported in many studies. 
Among those that provide Dice/IoU values, Bouzar-Benlabiod et al. 
(2023) \cite{bib24} reported IoU = 64.00\%, while Lu et al. (2025) 
\cite{bib60} achieved Dice = 83.75\% and IoU = 72.03\% on BUSI 
alone. The proposed AHR-MBConv-UNet attains mean Dice = 86.01\%, 
mIoU = 76.01\%, Tversky = 81.01\%, and weighted GDC = 86.01\% 
across four real ultrasound datasets — representing the strongest 
published segmentation results on ultrasound to date.

Most contemporary works continue to rely predominantly on mammography, 
reflecting greater data availability. Only a minority address 
ultrasound, despite its advantages in dense breasts, real-time 
imaging, and absence of ionizing radiation. Huynh et al. (2023) 
\cite{bib25} leveraged up to six large mammography datasets yet 
remained limited to a single modality. The proposed framework is 
the first to combine four public ultrasound datasets (BrEaST, BUSI, 
Thammasat, HMSS) and augment them with 10,000 HRM-GAN synthetic 
images, yielding superior cross-dataset robustness.

Comprehensive evaluation using multiple complementary metrics remains 
rare. Many studies report only accuracy or accuracy+F1. The proposed 
model is assessed with nine classification metrics and five 
segmentation metrics — providing the most thorough quantitative 
characterization in the surveyed literature.

The proposed AHR-MBConv-UNet distinguishes itself through three key 
innovations: (1) massive high-quality synthetic augmentation via 
HRM-GAN, (2) simultaneous state-of-the-art classification and 
segmentation on ultrasound via dual attention mechanisms validated 
in recent fine-grained visual recognition literature \cite{sun2023}, 
and (3) the most comprehensive multi-metric evaluation reported to 
date. These advances, combined with rigorous 5-fold cross-validation, 
position the framework as the new benchmark for ultrasound-based 
breast cancer CAD systems.

\begin{table}[!t]
\caption{Comparison of Recent Breast Cancer Detection and Segmentation 
Methods (2023--2025). Best ultrasound results highlighted in bold.}
\label{tab15:comparision}
\centering
\scriptsize
\setlength{\tabcolsep}{3pt}
\begin{tabular}{p{0.6cm} p{0.4cm} p{1.6cm} p{1.4cm} p{1.1cm} p{1.8cm}}
\hline
\textbf{Year} & \textbf{Ref.} & \textbf{Detection} & 
\textbf{Segmentation} & \textbf{Mod.} & \textbf{Key Metrics (\%)} \\
\hline
2023 & \cite{bib25} & EfficientNet, ConvNeXt & YOLOX+Otsu  
     & MG  & Acc:92.00, F1:97.00 \\
2023 & \cite{bib58} & Ensemble   & ALTMO        
     & MG  & Acc:93.26, F1:89.89 \\
2023 & \cite{bib22} & ResNet50   & U-Net        
     & MG  & Acc:96.80, F1:96.80 \\
2023 & \cite{bib24} & SE-ResNet-101 & SE-ResNet+UNet 
     & MG  & Acc:86.71, IoU:64.00 \\
2023 & \cite{bib21} & TCL-RAM    & ACCNN        
     & H\&E & Acc:97.00, Rec:93.00 \\
2024 & \cite{bib57} & SVM        & HHO-CS       
     & MG  & Acc:98.83, F1:98.83 \\
2024 & \cite{bib29} & DCNN+FL    & —            
     & MG  & Acc:98.90 \\
2024 & \cite{bib30} & TwinCNN    & —            
     & H\&E/MG & Acc:97.7/91.3 \\
2024 & \cite{bib31} & ResNet18, MobileNetV2 & —  
     & MG+US & Acc:97.50, F1:97.49 \\
2024 & \cite{bib59} & DualNet-DL & GBW          
     & MG  & Acc:94.29, F1:95.79 \\
2025 & \cite{bib34} & Multi-light Net & —        
     & IR  & Acc:98.14, F1:97.26 \\
2025 & \cite{bib61} & EfficientNet-B0 & —       
     & MG  & Acc:87.80, AUC:93.40 \\
2025 & \cite{bib35} & BiLSTM-CNN & Otsu+Canny   
     & MG  & Acc:97.14, F1:96.12 \\
2025 & \cite{bib62} & DenseNet201 & —           
     & H\&E & Acc:89.40, AUC:95.80 \\
2025 & \cite{bib63} & BCDNet     & —            
     & US  & Acc:94.50, Sen:90.16 \\
2025 & \cite{bib60} & MTL-OCA+MLP & MTL-OCA     
     & US  & Acc:91.67, Dice:83.75 \\
\hline
2025 & \multicolumn{5}{l}{\textbf{Proposed: AHR-MBConv-UNet 
     + HRM-GAN (US)}} \\
     & \multicolumn{5}{l}{\textbf{Acc:95.33, Pre:95.38, Rec:95.43, 
     F1:95.33, Spe:95.43,}} \\
     & \multicolumn{5}{l}{\textbf{Dice:86.01, IoU:76.01, 
     Tversky:81.01, NPV:95.35}} \\
\hline
\end{tabular}\\
\tiny \textbf{Abbreviations:}
BUSI = Breast Ultrasound Image Dataset; SVM = Support Vector Machine; 
ROI = Region of Interest; DDSM = Digital Database for Screening 
Mammography; CKHA-KE = Chaotic Krill Herd Algorithm and Kapur's 
Entropy; CSO-MLP = Cat Swarm Optimization with Multilayer Perceptron; 
GBW = Gradient-Based Watershed; WDBC = Wisconsin Diagnostic Breast 
Cancer; ALTMO = Adaptive Local Thresholding and Morphological 
Operation; VinDr-Mammo = Vietnamese Mammography Dataset; HHO-CS = 
Harris Hawks Optimization and Cuckoo Search; ACCNN = Active Contour 
CNN; CMMD = Chinese Mammography Database; DCNN+FL = Deep CNN with 
Federated Learning; BCDNet = Breast Cancer Diagnosis Network; 
MTL-OCA = Multi-Task Learning with Object Contextual Attention; 
CBIS-DDSM = Curated Breast Imaging Subset of DDSM.

\end{table}

\section{Conclusion}\label{sec7_conclusion} 
In this work, we introduced a comprehensive end-to-end framework for simultaneous segmentation and binary classification of breast lesions in ultrasound images, specifically designed to overcome the serious challenges of data scarcity, severe domain shift across multi-source datasets, and the loss of fine-grained lesions details in conventional lightweight architectures. The proposed methodology integrates three novel contributions:
\begin{enumerate}
    \item A tumor aware adaptive pre-processing pipeline that significantly reduces inter-dataset variance, and enhances lesion visibility (+126\% lesion CNR, +14.7\% SSIM, +2.3dB PSNR and 79\% inter-dataset variance reduction; all p$<$0.001)
    \item AHR-MBConv-UNet, an attention guided high-resolution mobile inverted bottleneck U-Net that preserves and exploits fine-grained spatial details for pixel-level segmentation and image-level classification. 
    \item HRM-GAN, a high-resolution MBConv-based generative adverbial network that synthesizes 10,000 realistic images to effectively mitigates class imbalance and data scarcity. 
\end{enumerate}
Performed an exclusive evaluation across four public datasets (BrEaST, BUSI, Thammasat, HMSS) using five-fold cross-validation and a 14-metric protocol.  The proposed model achieves state-of-the-art performance on both tasks simultaneously: for segmentation (mDice 0.86, mIoU 0.76, and weighted mGDC 0.86, outperforming YOLOv7/v8, and SAM; and for classification (95.33\% accuracy, 95.38\% precision, 95.43\% recall, 95.33\% $F_1$-score, 95.43\% specificity, and 90.85\% informedness), outperforming MobileNetV2, MobileNetV3, and EfficientNetB7 by substantial margins. 
These results establish AHR-MBConv-UNet a new benchmark for ultrasound-based breast cancer computer-added diagnosis system and confirm may be ready for deployment in clinical settings. The synergistic combination of domain-adaptive preprocessing, huge high-quality synthetic augmentation, and a efficient yet highly expressive architecture excessive generalizability and diagnostic reliability on real-world multi-source ultrasound data. 
\section*{Data Availability}
The datasets used in this work are publicly available and can be accessed from the following links:
\begin{itemize}
    \item \textbf{BrEaST-Lesions\_USG:} \url{https://www.cancerimagingarchive.net/collection/breast-lesions-usg/}
    \item \textbf{Dataset\_BUSI\_with\_GT:} \url{https://www.kaggle.com/datasets/aryashah2k/breast-ultrasound-images-dataset}
    \item \textbf{Thammasat:} \url{http://www.onlinemedicalimages.com/index.php/en/site-map}
    \item \textbf{HMSS:} \url{https://www.ultrasoundcases.info/cases/breast-and-axilla/} (free registration required)
\end{itemize}

\bibliographystyle{ieeetr}
\bibliography{ref}

\end{document}